\documentclass[letterpaper,10pt]{article}
\usepackage{style}
\newgeometry{vmargin={25mm}, hmargin={23mm,23mm}}
\usepackage[affil-it]{authblk}
\usepackage[numbers]{natbib}

\usepackage{microtype}
\usepackage{graphicx}
\usepackage{subcaption}
\usepackage{booktabs} % for professional tables
\usepackage{multirow}
\usepackage[parfill]{parskip}
\definecolor{mydarkblue}{rgb}{0,0.08,0.60}
\hypersetup{ %
    colorlinks=true,
    linkcolor=mydarkblue,
    citecolor=mydarkblue,
    filecolor=mydarkblue,
    urlcolor=mydarkblue,
}

\newcommand{\scar}{\textsc{Scar}}
\newcommand{\scarcal}{\scar{}-Cal}
\newcommand{\best}[1]{\textbf{#1}}
\newcommand{\mJustRL}{JustRL-DeepSeek-1.5B}
\newcommand{\mDAPO}{DAPO-Qwen-32B}
\newcommand{\mSimpleRL}{Qwen-2.5-32B-SimpleRL-Zoo}
\newcommand{\mORZ}{Open-Reasoner-Zero-7B}
\newcommand{\mOLMo}{OLMo2-1B-Instruct}
\newcommand{\mQwenMath}{Qwen2.5-Math-7B}
\newcommand{\mDeepSeekMath}{DeepSeek-Math-7B-Instruct}
\newcommand{\pJustRL}{\mJustRL{} on DAPO-Math}
\newcommand{\pDAPO}{\mDAPO{} on DAPO-Math}
\newcommand{\pSimpleRL}{\mSimpleRL{} on the released math mixture}
\newcommand{\pORZ}{\mORZ{} on the released math mixture}
\newcommand{\pOLMoGSM}{\mOLMo{} on GSM8K}
\newcommand{\pQwenAimeFive}{\mQwenMath{} on AIME 2025}
\newcommand{\pQwenAimeSix}{\mQwenMath{} on AIME 2026}
\newcommand{\pDSAime}{\mDeepSeekMath{} on AIME 2025}

\newcommand{\sJustRL}{JustRL}
\newcommand{\sDAPO}{DAPO}
\newcommand{\sSimpleRL}{SimpleRL}
\newcommand{\sORZ}{ORZ}
\newcommand{\sOLMo}{OLMo/GSM8K}
\newcommand{\sQwenFive}{Qwen/AIME25}
\newcommand{\sQwenSix}{Qwen/AIME26}
\newcommand{\sDSAime}{DS-Math/AIME25}

\newsavebox{\fitbox}
\newcommand{\dd}[1]{\,{\tiny$#1$}}
\newcommand{\fitwidth}[1]{%
  \sbox{\fitbox}{#1}%
  \ifdim\wd\fitbox>\textwidth
    \resizebox{\textwidth}{!}{\usebox{\fitbox}}%
  \else
    \usebox{\fitbox}%
  \fi}

\title{The Scar of RL: Membership Inference Attack for Reasoning Models}

\makeatletter
\renewcommand{\@fnsymbol}[1]{%
    *}
\makeatother
\newcommand{\samethanks}[1][\value{footnote}]{\footnotemark[#1]}

\author[1,2]{Ilia Mahrooghi}
\author[1,2]{Emmanuel Abbe\thanks{Equal supervision.}}
\author[1]{Antoine Bosselut\samethanks}

\affil[1]{EPFL}
\affil[2]{Apple}

\date{}

\begin{document}

\maketitle

% ===== ABSTRACT =============================================================
\begin{abstract}
Reinforcement learning (RL) is a critical post-training stage of frontier reasoning models. However, the prompts used during RL training are rarely disclosed, making it difficult to determine whether benchmark questions used to evaluate post-trained models were included during RL training, which would bias downstream evaluations. Existing membership inference attacks, developed primarily for pretraining and supervised fine-tuning, typically exploit reduced loss on observed target sequences. However, this principle does not translate directly to RL, where training optimizes rewards over model-generated trajectories rather than computing loss on fixed ground-truth sequences. To adapt membership inference to the RL regime, we examine how RL training leaves traces in generated outputs rather than loss values. We find that RL prompt exposure can leave complementary signals in the model’s generated outputs, such as higher confidence in sampled continuations, more consistent solution paths and final answers, more saturated verifier outcomes, and reduced variance across independent rollouts. However, because the magnitude of these signatures varies substantially across model and tasks, no single signal reliably distinguishes seen prompts from unseen ones. In response, we introduce SCAR, which defines 15 measurable signatures of RL exposure, organized into four axes (Self-sharpening, Collapse, Answer saturation, and Rollout-sharpening), and combines them through label-free multi-axis aggregation, avoiding reliance on any single signature. Across eleven unsupervised aggregation rules, combining the four axes consistently improves macro-average performance over individual signatures. Evaluated on the task of prompt membership inference across diverse model–dataset pairs, our strongest aggregation reaches a mean ROC-AUC of $0.764$, compared to $0.673$ for the strongest individual baseline.
\end{abstract}

% ===== 1 INTRODUCTION =======================================================
\section{Introduction}
Reinforcement Learning with Verifiable Rewards (RLVR) is a crucial stage in training reasoning models. In RLVR methods, a policy typically samples candidate solutions, an automatic verifier scores them, and the policy is updated to more likely generate higher-reward outputs \citep{shao2024deepseekmath,deepseek2025r1,lambert2024tulu3}. The prompt sets used at this stage are often assembled from competition archives, scraped problem banks, and synthetic mixtures, but are rarely disclosed. This opacity creates the possibility that reasoning benchmark prompt sets may be used during RLVR training stages, and that measured performance gaps between competing models could be
biased by exposure to even a small number of evaluation questions during training. To avoid favoring systems that are contaminated with benchmarks, practitioners therefore need a way to assess whether benchmark questions were included in a model's RL training data.

Membership inference is a natural solution for this \textit{auditing} problem, but does not transfer cleanly to RL. Existing membership inference attacks for pretraining and supervised fine-tuning assume access to a candidate sequence whose membership is being tested, and exploit how the model scores that sequence \citep{yeom2018privacy,shi2024mink,zhang2025minkpp,mattern2023neighborhood,carlini2022lira}. In contrast, RL trains on online, model-generated rollouts that are not retained after optimization. As a result, the auditor only possesses the prompt, with no fixed target sequence to score. We therefore examine signatures of RL exposure in the distribution of generated solutions.

Recent RL-specific membership attacks suggest that training exposure can be detected from properties of a model's outputs \citep{zhang2026minknn,tao2025selfcritique}. We find, however, that no single signal reliably captures this effect across models and training settings. Instead, RL exposure can leave signatures across four axes. Observed prompts may differ in the probabilities assigned to sampled continuations, the similarity of generated solution trajectories and answers, the saturation of outcomes, and the variation across rollouts. However, the magnitude of these effects varies substantially across models and datasets, leading signatures that separate members for one dataset to be uninformative for others. A robust detector must therefore combine complementary signatures rather than rely on any single signature.

In this work, we introduce SCAR (Self-sharpening, Collapse, Answer saturation, and Rollout-sharpening), a label-free membership inference attack (MIA) framework for RL models. SCAR operates by extracting behavioral signatures along four distinct axes of prompt exposure and combining them through unsupervised aggregation. Our contributions are threefold. First, we identify 15 measurable signatures of RL prompt exposure, organized into four complementary behavioral axes. Second, we show through controlled training dynamics that these signatures separate seen from unseen prompts progressively, though no single signature is uniformly reliable across checkpoints or model–dataset pairs. Finally, we combine the four axes into a scalar membership score through label-free aggregation and demonstrate that this approach is robust across eleven aggregation rules, reaching $0.764$ mean ROC-AUC compared with $0.673$ for the strongest individual baseline.

% ===== 2 RELATED WORK =======================================================
\section{Related work}

\paragraph{Detecting RL training data.}
Recent work has begun studying membership specifically at the reinforcement-learning stage. Self-Critique \citep{tao2025selfcritique} detects exposure through changes in token-entropy profiles under self-revision. Min-kNN \citep{zhang2026minknn} instead samples multiple completions and measures their nearest-neighbour edit distances, motivated by the structural convergence of reasoning trajectories after RL. Both approaches depart from conventional sequence-level membership inference by examining properties of model-generated outputs. In contrast, SCAR aggregates complementary membership signatures rather than relying on a single signal.

\paragraph{Membership inference for language models.}
Classical membership inference for language models identifies training examples using shadow models \citep{shokri2017membership}, loss thresholds \citep{yeom2018privacy}, likelihood-ratio calibration \citep{carlini2022lira}, neighbourhood comparison \citep{mattern2023neighborhood}, or lower-tail token likelihoods such as Min-K\% and Min-K\%++ \citep{shi2024mink,zhang2025minkpp}. ReCaLL similarly calibrates membership using relative conditional likelihoods \citep{xie2024recall}. These methods generally assume access to a candidate sequence whose likelihood can be evaluated. Other work improves robustness by aggregating evidence at the document or dataset level \citep{meeus2024neurons,maini2024dataset}. Large-scale evaluations nevertheless show that membership signals can become weak once distribution shift between members and non-members is carefully controlled \citep{duan2024membership}. In contrast, SCAR addresses RL-stage membership inference by analyzing the distribution of newly sampled rollouts rather than the likelihood of known training sequences.

\paragraph{Benchmark contamination and RL dynamics.}
A related literature detects benchmark contamination without necessarily identifying the training stage, using memorized example orderings \citep{oren2024proving}, benchmark reconstruction \citep{golchin2024timetravel,sainz2023nlp}, confidence under matched perturbations \citep{zhang2024pacost}, and lexical or semantic overlap \citep{xu2024benchmarking,yang2023rethinking}. Separately, analyses of reasoning-oriented RL show that optimization can concentrate the policy distribution, reduce entropy and response diversity \citep{cui2025entropy,jin2026entropy}, alter pass@$k$ behaviour \citep{yue2025passk}, and place disproportionate updates on uncertain tokens \citep{wang2025forking}. Together, these results suggest that RL can leave observable changes in the distribution of generated solutions. Motivated by these findings, SCAR exploits changes in the rollout distribution to identify prompts used during RL training.

% ===== 3 PROBLEM SETTING ====================================================
\section{Problem Setting} \label{sec:prob_set}

\subsection{RL Membership Inference}
\label{sec:threat}
RLVR begins with a base policy $\pi_{\theta_0}$ and a set of prompts  $\mathcal{D}_{\mathrm{RL}}$ used for generating roll-outs. These rollouts receive rewards from a task verifier, which are used to update the policy, producing an eventual post-RL policy $\pi_\theta$. In our formulation of RL membership inference, an auditor is given a pool of $n$ candidate questions $\mathcal{Q}=\{q_1,\ldots,q_n\}$ (which we refer to as the \textit{audit pool}), where each question has an unobserved membership label \(y_q=\mathbf{1}[q\in\mathcal{D}_{\mathrm{RL}}]\). The goal is to construct a score function $f(\pi_\theta,\mathcal{Q},q)\in\mathbb{R}$ that ranks questions by evidence of RL exposure, with larger values indicating greater evidence of membership in $\mathcal{D}_{\mathrm{RL}}$. We assume the auditor can sample responses from $\pi_\theta$ and obtain the log-probability of each sampled token, but has no access to model parameters, gradients, optimizer state, or RL training data. For tasks with verifiable answers, the auditor can also use the task verifier to construct the Answer saturation axis from the model's extracted final answers.

Following prior membership inference attacks \citep{yeom2018privacy,shi2024mink,zhang2025minkpp,zhang2026minknn,tao2025selfcritique}, we assign scalar membership scores rather than binary predictions. Since converting scores into binary decisions requires threshold calibration, we evaluate ranking performance using ROC-AUC and report TPR at low FPR to assess detection in more stringent auditing regimes \citep{carlini2022lira}.

\subsection{From Likelihood Training to Reward Optimization}
\label{sec:training-objectives}

The distinction between RL and other training stages stems from their optimization objectives. Both pretraining and supervised fine-tuning
(SFT) optimize the likelihood of the data distribution: pretraining increases the likelihood of observed
sequences, while SFT increases the likelihood of a fixed target response $a$
conditioned on a prompt $q$,
\begin{equation*}
\mathcal{L}_{\mathrm{PT}}
=
-\mathbb{E}_{x \sim \mathcal{D}_{\mathrm{PT}}}
\left[
\sum_{t=1}^{|x|}
\log \pi_\theta(x_t \mid x_{<t})
\right],
\qquad
\mathcal{L}_{\mathrm{SFT}}
=
-\mathbb{E}_{(q,a)\sim\mathcal{D}_{\mathrm{SFT}}}
\left[
\log \pi_\theta(a \mid q)
\right],
\end{equation*}

where $\mathcal{D}_{\mathrm{PT}}$ and $\mathcal{D}_{\mathrm{SFT}}$ are training distributions. In both settings, the optimization objective is defined on an observed target
sequence and favors assigning higher likelihood to that sequence. RL changes this structure. Rather than fitting a fixed response, the policy
generates its own rollouts and is updated according to their rewards:
\begin{equation}
\max_\theta \;\;
\mathbb{E}_{q \sim \mathcal{D}_{\mathrm{RL}}}
\mathbb{E}_{u \sim \pi_\theta(\cdot \mid q)}
\left[R(u,q)\right].
\label{eq:RL}
\end{equation}

Consequently, we hypothesize that exposure to a prompt during RL generally affects the distribution of generated solutions more broadly in comparison to earlier training stages, where effects are concentrated on a particular target response. This motivates examining multiple
properties of the rollout distribution when characterizing the effect of RL
exposure.

\section{RL Membership Signatures}
\label{sec:signatures}

The central question of our work is how RL training exposure manifests in a model's generated solutions. Unlike pretraining membership inference, there is no known response whose likelihood can be directly evaluated. We therefore study how RL exposure changes the model's distribution over newly sampled solutions and identify several distinct signatures in these rollouts, which we organize into four axes: Self-sharpening, Collapse, Answer saturation, and Rollout-sharpening.
 
% ---------------------------------------------------------------------------
\subsection{Four Signature Axes}
\label{sec:method-axes}

Motivated by the effects of reward optimization on generated solutions, we introduce four hypothesized axes of RL exposure: increased confidence in sampled continuations, concentration of solution trajectories, saturation of final-answer outcomes, and reduced variability across independent rollouts. We operationalize the four axes through 15 measurable signatures. To test their membership relevance, we track all 15 signatures throughout controlled GRPO training on GSM8K, examining how their values differ between seen and unseen prompts across checkpoints. We further evaluate their discriminative power across eight model--dataset pipelines (\Cref{tab:axis,tab:axis-ablation}). These analyses provide empirical evidence for complementary membership signatures, while showing that no single signature is uniformly informative. All signatures are computed from $N$ independently generated solutions for each question. Signature definitions are fixed across experiments, with complete details in Appendix~\ref{app:features}. The table of all notations are detailed in Table~\ref{tab:allfeats}.

\paragraph{S: Self-sharpening within a rollout.}
GRPO \citep{shao2024deepseekmath} updates the policy toward sampled completions with positive group-relative
advantage. For intuition, consider the unclipped policy-gradient form of GRPO:
\begin{equation} \mathcal{J}_{\mathrm{GRPO}} = \mathbb{E}_{q\sim\mathcal{D}_{\mathrm{RL}}} \mathbb{E}_{u_1,\ldots,u_G\sim\pi_\theta(\cdot\mid q)} \left[ \frac{1}{G}\sum_{i=1}^{G} \hat A_i \frac{1}{T_i}\sum_{t=1}^{T_i} \log \pi_\theta(x_t^i\mid q,x_{<t}^i) \right], \qquad \hat A_i=\frac{R_i-\bar R}{\operatorname{sd}(R)}. \label{eq:grpo} \end{equation}
Tokens in positive-advantage rollouts will be pushed toward higher probability, while tokens in negative-advantage rollouts are pushed down. Exposure to a prompt can therefore sharpen the probability profile of rewarded continuations, particularly around uncertain decision points \citep{wang2025forking}. We capture this signal using the lower tail $\operatorname{mink}_{20}(L_i)$ (see Table~\ref{tab:allfeats} for definition), the fraction of tokens below a threshold $\tau_{\mathrm{low}}$, the median token log-probability, the mean log-probability over the final quarter of generated solution, and the negative interquartile range within each rollout. Each signature is computed within a rollout and averaged over the $N$ rollouts and produce separate signatures.

\paragraph{C: Trajectory collapse.}
RLVR can reduce policy entropy and response diversity, concentrating probability
mass on fewer reasoning trajectories
\citep{jin2026entropy,jang2026badapples,zhang2026minknn}. This observation motivates the
hypothesis that repeated exposure to a prompt makes its rollout distribution
more concentrated around a small set of similar solution paths. In a group of rollouts for the same question, we measure this
effect at complementary granularities using the closest-pair normalized edit
distance, cross-rollout token entropy at aligned positions, and the fraction of
rollouts within distance $\tau_{\mathrm{dist}}$ of the medoid (i.e., the rollout whose text is most similar to others on average). Together, these
signatures capture local repetition and broader concentration in the rollout
distribution.

\paragraph{A: Answer saturation.}
Because RL directly optimizes a verifier reward, exposure should concentrate the distribution of final outcomes. Under independent rollouts, $\Pr(\text{solved at least once})=1-(1-p_q)^N$ and $\Pr(\text{solved every time})=p_q^N$, where $p_q$ is probability of solving question $q$, distinguishing occasional success from saturation. Moreover, \citet{mahrooghi2026goldilocks} shows that under binary rewards the policy-gradient magnitude contains the factor $\sqrt{p_q(1-p_q)}$, so the learning signal vanishes as $p_q\to0$ or $p_q\to1$. Finally, motivated by self-consistency \citep{wang2023selfconsistency}, we measure the mass on the correct modal answer and the margin $\hat p_{\mathrm{ans}}(a_{(1)})-\hat p_{\mathrm{ans}}(a_{(2)})$, where $a_{(1)}$ and $a_{(2)}$ denote the most and second-most frequent
answers, capturing concentration of the final-answer distribution beyond correctness alone.

\paragraph{R: Rollout-sharpening across rollouts.}
While self-sharpening (S) measures confidence \emph{within} a rollout, rollout-sharpening (R) evaluates whether
these confidence values are consistent \emph{across} independent
generations. RLVR has been observed to narrow the reasoning distribution
and reduce response diversity \citep{yue2025passk,jin2026entropy}. These observations motivate testing whether RL exposure also reduces
cross-rollout variation in such summaries.
%Let $z_i$ denote a rollout-level summary, such as the mean log-probability $\bar L_i$ or near-certain token fraction $v_i$. 
We use the negative max--median gap between mean log-probabilities of rollouts $-(\max_i \bar L_i-\operatorname{median}_i \bar L_i)$,
which measures how far the most confident rollout stands above the
typical rollout, and the negative MAD of near-certain token fractions
$-\operatorname{median}_i|v_i-\operatorname{median}_j v_j|$,
a robust measure of variation in near-certain token rates.
Larger values indicate a smaller upper confidence gap and lower
median variability, respectively.

\begin{figure}[t]
\centering
\begin{subfigure}[b]{0.48\textwidth}
    \centering
    \includegraphics[width=\textwidth]{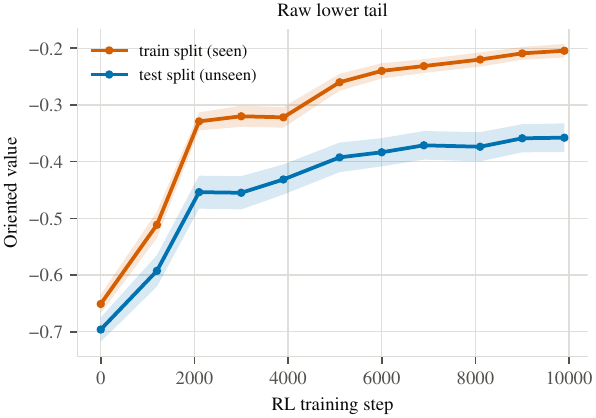}
    \caption{Self-sharpening: lower-tail token likelihood.}
\end{subfigure}
\hfill
\begin{subfigure}[b]{0.48\textwidth}
    \centering
    \includegraphics[width=\textwidth]{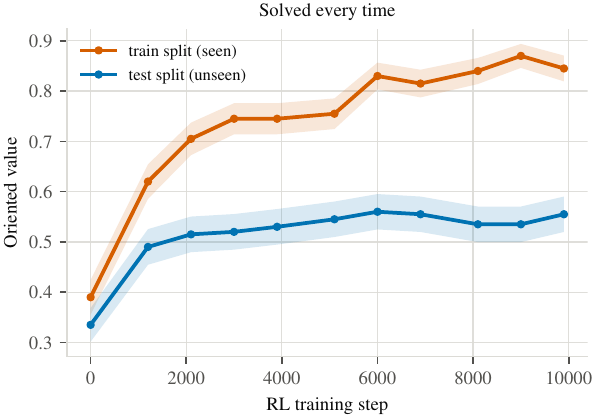}
    \caption{Answer saturation: solved every rollout.}
\end{subfigure}
\caption{\textbf{Examples of signature dynamics during GRPO training on GSM8K}. Seen prompts increasingly separate from unseen prompts in both token-level confidence and outcome saturation.}
\label{fig:gsm8k-feature-examples}
\end{figure}

These axes capture complementary manifestations of the same training event. Existing detectors effectively read individual axes of this collection, but their effectiveness changes substantially across checkpoints and benchmarks
(Table~\ref{tab:axis}). More generally, we observe the axis carrying the strongest membership signal depends on the audited model, motivating combining evidence across all four axes rather than relying on any single signature.

\subsubsection{Evidence from training dynamics.}
To examine how the proposed signatures emerge during training, we train
OLMo2-1B \citep{olmo2024two} on the GSM8K training set \citep{cobbe2021gsm8k} with GRPO and evaluate all 15 signatures (\Cref{app:feature-dynamics}) at 11 checkpoints.
As training progresses, seen prompts develop
higher token confidence, more concentrated solution paths, more reliable
answers, and greater consistency across rollouts than unseen prompts.
\Cref{fig:gsm8k-feature-examples} illustrates this evolution
for two representative signatures: lower-tail token likelihood (which belongs to axis S )
and the solved-every-rollout (which belongs to axis A) signature. However, we also observe that the signatures for both seen and unseen prompts changes during RL training. Consequently, a signature changing during RL is not sufficient to conclude membership inference and the more informative membership-relevant quantity is the differential change between the two populations. \Cref{fig:gsm8k-feature-examples}  Appendix~\ref{app:feature-dynamics}
reports the full training dynamics of all signatures.

% ===== 4 METHOD =============================================================
\section{Label-Free Multi-Axis Aggregation}
\label{sec:method}

\begin{figure}[h]
\centering
\includegraphics[width=0.99\textwidth]{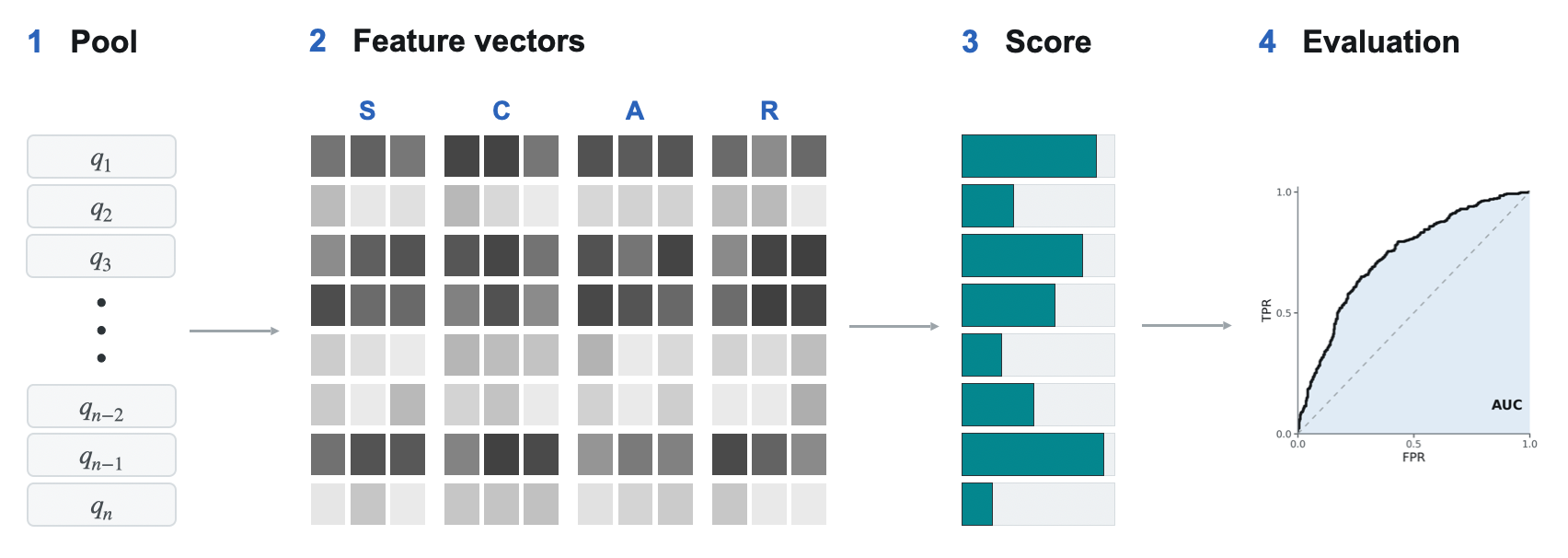}
\caption{\textbf{Overview of \scar{}.}
For each candidate prompt, we sample $N$ rollouts, extract 15 signatures
organized into four axes (S, C, A, R), and combine the axis scores
through label-free aggregation to obtain a membership score.
Membership labels are used only for evaluation.}
\label{fig:pipeline}
\end{figure}

Having introduced the 15 signatures across four axes, we now describe
how \scar{} combines them into a membership score without labeled
examples. Our pipeline (depicted in \Cref{fig:pipeline}) consists of three stages. First, for each candidate prompt, we sample $N$ independent rollouts from the post-RL policy and collect their token log-probabilities, generated solutions, and final answers. Second, we compute the 15 signatures and combine them into four axis scores, representing Self-sharpening (S), Collapse (C), Answer saturation (A), and Rollout-sharpening (R). Finally, we aggregate these scores using the unlabeled audit pool to assign each prompt a scalar membership score, with larger values indicating stronger evidence of RL exposure. 

Because the informativeness of each axis varies across models and
datasets and is unknown to the auditor, we treat aggregation as a
modular component of \scar{} rather than relying on a single rule.
We evaluate eleven label-free aggregation strategies and adopt
Self-Calibrated Axis Fusion (\scarcal{} \ref{sec:self-calibrated-fusion}) as our default, as it achieves
the highest macro-average ROC-AUC across the eight evaluated pipelines.

% ---------------------------------------------------------------------------
\subsection{Self-Calibrated Axis Fusion}
\label{sec:self-calibrated-fusion}

We use Self-Calibrated Axis Fusion (\scarcal{}) as our default aggregation
rule. It combines the four axes using only the unlabeled audit pool,
without requiring membership labels or model-specific calibration.
The procedure consists of three steps: constructing balanced axis scores,
estimating their reliability, and refining their combination to account
for dependencies between axes. Other label-free aggregation rules over
the same representation are evaluated in \Cref{fig:agg}.

\subsubsection{Balanced axis construction}
\label{sec:method-fusion}

We first combine the 15 signatures into four axis scores. Let $\Phi_f(q)$
denote a signature, where larger values indicate stronger
evidence of membership, and let $\operatorname{norm}(\cdot)$ denote z-score standardization, obtained by subtracting the pool mean and dividing by the pool standard deviation. For each axis
$a\in\mathcal{A}=\{S,C,A,R\}$ with signature set $\mathcal{F}_a$, we define
\begin{equation}
\mathbf{A}_{\cdot a}
=
\operatorname{norm}\!\left(
\frac{1}{|\mathcal{F}_a|}
\sum_{f\in\mathcal{F}_a}
\operatorname{norm}(\Phi_f)
\right).
\label{eq:axismatrix}
\end{equation}
The resulting matrix $\mathbf{A}\in\mathbb{R}^{n\times4}$ represents
each question through four standardized axis scores. Standardizing
signatures before averaging and axes afterward prevents differences in
signature scale or the number of signatures per axis from determining their relative contributions.

\subsubsection{Label-free reliability weighting}
\label{sec:method-weights}

The informativeness of each axis may vary across model--dataset pairs
and is unknown to the auditor \textit{a priori}. We therefore estimate axis reliability
from two complementary properties of the unlabeled pool: agreement
with the remaining axes and separation into two latent groups.
Denoting these weights by $w_a^{\mathrm{agr}}$ and
$w_a^{\mathrm{sep}}$, respectively, we obtain the initial weights
and membership scores as
\begin{equation}
w_a^{(0)}
=
w_a^{\mathrm{agr}}w_a^{\mathrm{sep}},
\qquad
s^{(0)}=\mathbf{A}w^{(0)}.
\end{equation}
This weighting favors axes that exhibit both agreement with the
other axes and distinct structure within the audit pool,
without using membership labels. The two reliability weights are following.

\paragraph{Agreement weight.} If several axes capture different manifestations of the same membership signal, an informative axis should tend to agree with the consensus of the others. For axis $a$, define the leave-one-out consensus $\bar{\mathbf{A}}^{(-a)}=(K-1)^{-1}\sum_{a'\neq a}\mathbf{A}_{\cdot a'}$. We set 

\begin{equation} 
w_a^{\mathrm{agr}} = \max\!\left( 0,\, \operatorname{corr}\!\left( \mathbf{A}_{\cdot a}, \bar{\mathbf{A}}^{(-a)} \right) \right). 
\label{eq:agreement-weight} 
\end{equation} 

Negative correlations are clipped to zero so that an axis that moves against the consensus is ignored rather than reversed. 

\paragraph{Mixture-separation weight.} 
Agreement may miss an informative axis with a distinct membership signal, so we also assess whether its scores separate into two latent groups. For each axis we fit $\pi_1\mathcal{N}(\mu_{a,1},\sigma_{a,1}^2) +\pi_2\mathcal{N}(\mu_{a,2},\sigma_{a,2}^2)$ and define 

\begin{equation} 
w_a^{\mathrm{sep}} = \frac{|\mu_{a,1}-\mu_{a,2}|} {\sqrt{(\sigma_{a,1}^2+\sigma_{a,2}^2)/2}}. 
\label{eq:separation-weight} 
\end{equation} 

This is a label-free analogue of Cohen's $d$ \citep{cohen1988power}. Multiplying $w_a^{\mathrm{agr}}$ and $w_a^{\mathrm{sep}}$ yields the seed weights.

\subsubsection{Covariance-aware tail refinement}
\label{sec:method-refine}

The initial weighting evaluates axis reliability separately but does
not explicitly account for dependencies between axes. To incorporate
their joint information, we use the highest- and lowest-scoring
$\rho=0.30$ fractions of $s^{(0)}$ as pseudo-seen and pseudo-unseen
groups. From these groups, we estimate the difference in axis means
$\delta$ and the pooled within-group covariance $\widehat{\Sigma}$.
We then apply a regularized Fisher-style refinement:
\begin{equation}
\Sigma_\lambda
=
(1-\lambda)\widehat{\Sigma}
+
\lambda\operatorname{diag}(\widehat{\Sigma}),
\qquad
w^{(1)}
=
\bigl(\Sigma_\lambda+\varepsilon\mathbf{I}\bigr)^{-1}\delta,
\qquad
s^{(1)}
=
\mathbf{A}w^{(1)}.
\label{eq:refine}
\end{equation}
The covariance adjustment reduces redundant contributions from
correlated axes while retaining complementary information. We use
$\lambda=0.1$, $\varepsilon=10^{-6}$, and a single refinement step
across all experiments. The resulting $s^{(1)}$ provides the final
membership ranking. Appendix~\ref{app:aggregation-details} gives
the complete construction and its connection to Fisher's
linear discriminant.

% ===== 5 SETUP ==============================================================
\section{Experiments}
\label{sec:setup}

\paragraph{Benchmarks and audit protocol.}
We evaluate eight model--dataset pairs: four public RL-trained checkpoints and
four controlled GRPO runs with known membership. The public models are
\mJustRL{} \citep{he2025justrl,deepseek2025r1}, \mDAPO{} \citep{yu2025dapo,qwen2024qwen25}, \mSimpleRL{} \citep{zeng2025simplerl}, and \mORZ{} \citep{hu2025orz}, spanning 1.5B--32B parameters.
The controlled runs consist of \mOLMo{} \citep{olmo2024two} on GSM8K, \mQwenMath{} \citep{yang2024qwen25math} on AIME 2025
and 2026, and \mDeepSeekMath{} \citep{shao2024deepseekmath} on AIME 2025. For the AIME experiments, we split
the competition problems into train and held-out halves and augment the training
half with NuminaMath \citep{numina2024math}, reducing distribution-shift confounds between members and
non-members \citep{duan2024membership}. At audit time, for each question, we use
$N=16$ rollouts
 and apply the
same \scarcal{} configuration throughout, with $\lambda=0.1$, $\rho=0.30$, and one
refinement step. Full details are given in Appendix~\ref{app:grpo} and \ref{app:data}.

\paragraph{Baselines and evaluation.}
We compare against five standard membership attacks. \textbf{PPL}
\citep{yeom2018privacy} uses mean sampled token log-probability. 
\textbf{Min-K\%} \citep{shi2024mink} averages the lowest $k\%$ of sampled token
log-probabilities. \textbf{Min-K\%++} \citep{zhang2025minkpp} additionally requires the full
next-token distribution and thus assumes a stronger access model. Since there is no known target response whose likelihood can be
evaluated when evaluating RL membership, we compute these baseline scores on the model's generated
completions rather than on the prompt tokens. \textbf{Min-kNN} \citep{zhang2026minknn} measures
nearest-neighbour similarity across rollouts, and \textbf{Self-Critique (SC)}
\citep{tao2025selfcritique} compares greedy and self-revised entropy profiles.
 We report ROC-AUC and TPR at $5\%$ and $10\%$ FPR.

% ===== 6 RESULTS ============================================================
\section{Results}
\label{sec:results}

\subsection{Ranking accuracy}
\label{sec:results-auc}

Table~\ref{tab:main} reports ROC-AUC across the pipelines, confirming
that no single baseline is reliable across settings. Min-kNN is strong on ORZ
and SimpleRL, but falls close to random on DS-Math/AIME25, while PPL and
Min-K\% exhibit the opposite pattern. \scarcal{} is the only method that stays
clear of chance in every setting, with a worst-case AUC of $.687$ compared with
$.523$ for Min-kNN, the strongest baseline by mean AUC, across both public RL
checkpoints and controlled GRPO runs. On some pipelines, \scarcal{} matches
rather than exceeds the strongest baseline for that pipeline, but which baseline is most
informative cannot be known without membership labels. By combining
complementary signatures without such labels, \scarcal{} provides more reliable
performance across settings. 

% Uncertainty corresponds to $\pm1$ bootstrap standard deviation over
% 4000 paired resamples of each audited question pool and captures
% question-sampling variability within each pipeline, not variation across
% checkpoints.

\begin{table}[t]
\centering
\scriptsize
\setlength{\tabcolsep}{2.4pt}
\caption{\textbf{ROC-AUC across eight model--dataset pipelines}. Values are point estimates with
$\pm 1$ bootstrap standard deviation over $4000$ paired resamples where available.
Bold marks the best method per column. $\dagger$ denotes baselines that require
access to the full next-token distribution. \scarcal{} (base) reports performance using the base policy $\pi_{\theta_0}$ for the four controlled runs, providing a control for \scarcal's performance.}
\label{tab:main}
\fitwidth{%
\begin{tabular}{lrrrrrrrrr}
\toprule
Method & \sJustRL & \sDAPO
& \sSimpleRL & \sORZ
& \sOLMo & \sQwenFive
& \sQwenSix & \sDSAime & Mean \\
\midrule

PPL
& .667\dd{\pm.022}
& .716\dd{\pm.020}
& .628\dd{\pm.023}
& .681\dd{\pm.022}
& .617\dd{\pm.028}
& .656\dd{\pm.109}
& .684\dd{\pm.102}
& .569\dd{\pm.116}
& .652\dd{\pm.026} \\

Min-K\%
& .680\dd{\pm.022}
& .729\dd{\pm.020}
& .635\dd{\pm.022}
& .683\dd{\pm.022}
& .617\dd{\pm.028}
& .656\dd{\pm.109}
& .689\dd{\pm.102}
& .569\dd{\pm.114}
& .657\dd{\pm.026} \\

Min-kNN
& .633\dd{\pm.023}
& .738\dd{\pm.020}
& .741\dd{\pm.020}
& .817\dd{\pm.018}
& .637\dd{\pm.028}
& .574\dd{\pm.115}
& .724\dd{\pm.094}
& .523\dd{\pm.118}
& .673\dd{\pm.028} \\

Self-Critique$^{\dagger}$
& .521\dd{\pm.018}
& .558\dd{\pm.023}
& .518\dd{\pm.017}
& .553\dd{\pm.023}
& .511\dd{\pm.019}
& .518\dd{\pm.073}
& .609\dd{\pm.085}
& .677\dd{\pm.097}
& .558\dd{\pm.019} \\

Min-K\%++$^{\dagger}$
& .633\dd{\pm.023}
& .671\dd{\pm.021}
& .615\dd{\pm.023}
& .646\dd{\pm.022}
& .570\dd{\pm.029}
& .538\dd{\pm.117}
& .653\dd{\pm.102}
& .482\dd{\pm.113}
& .601\dd{\pm.026} \\

\midrule
\scarcal{}
& \best{.711}\dd{\pm.021}
& \best{.809}\dd{\pm.018}
& \best{.743}\dd{\pm.020}
& \best{.830}\dd{\pm.017}
& \best{.691}\dd{\pm.027}
& \best{.687}\dd{\pm.106}
& \best{.787}\dd{\pm.087}
& \best{.851}\dd{\pm.075}
& \best{.764}\dd{\pm.021} \\

\midrule

\scarcal{} (base)
& -- & -- & -- & --
& .553\dd{\pm.029}
& .523\dd{\pm.118}
& .533\dd{\pm.111}
& .492\dd{\pm.116}
& -- \\

\bottomrule
\end{tabular}}
\end{table}

\subsection{Behaviour at low false-positive rates}
\label{sec:results-tpr}

ROC-AUC summarizes performance across all thresholds, but practical auditing
requires reliable detection at low false-positive rates. \Cref{tab:tpr} reports
TPR at $5\%$ and $10\%$ FPR. Our results mirror the
ROC-AUC results: no single baseline dominates across pipelines, whereas
multi-axis aggregation provides more consistent low-FPR detection. The gains are especially pronounced on the controlled AIME runs, where individual baselines are often unstable or near zero.

\begin{table}[h]
\centering
\scriptsize
\setlength{\tabcolsep}{2.0pt}
\renewcommand{\arraystretch}{0.92}
\caption{\textbf{TPR at low-FPR operating points}. Values are point estimates with
$\pm 1$ bootstrap standard deviation over $4000$ paired resamples where
available. Bold marks the best method per column. $\dagger$ denotes baselines that require
access to the full next-token distribution.}
\label{tab:tpr}
\fitwidth{%
\begin{tabular}{cl cccccccc c}
\toprule
FPR & Method & \sJustRL & \sDAPO & \sSimpleRL & \sORZ
& \sOLMo & \sQwenFive & \sQwenSix & \sDSAime & Mean \\
\midrule

\multirow{6}{*}{5\%}
& PPL
& \best{.180}\dd{\pm.027}
& .167\dd{\pm.035}
& .083\dd{\pm.028}
& .100\dd{\pm.049}
& .110\dd{\pm.035}
& .154\dd{\pm.123}
& .000\dd{\pm.187}
& .308\dd{\pm.132}
& .138 \\

& Min-K\%
& \best{.180}\dd{\pm.026}
& \best{.187}\dd{\pm.037}
& .093\dd{\pm.032}
& .100\dd{\pm.052}
& \best{.115}\dd{\pm.033}
& .154\dd{\pm.123}
& .000\dd{\pm.189}
& .308\dd{\pm.132}
& .142 \\

& Min-kNN
& .130\dd{\pm.031}
& .183\dd{\pm.055}
& \best{.240}\dd{\pm.048}
& \best{.240}\dd{\pm.053}
& .090\dd{\pm.028}
& .077\dd{\pm.177}
& .067\dd{\pm.202}
& .000\dd{\pm.128}
& .128 \\

& Self-Critique$^{\dagger}$
& .037\dd{\pm.014} & .070\dd{\pm.015} & .103\dd{\pm.017} & .063\dd{\pm.022}
& .055\dd{\pm.024}
& .077\dd{\pm.145}
& .000\dd{\pm.105}
& .154\dd{\pm.135}
& .070 \\

& Min-K\%++$^{\dagger}$
& .140\dd{\pm.023} & .147\dd{\pm.046} & .097\dd{\pm.027} & .110\dd{\pm.029}
& .105\dd{\pm.033}
& .077\dd{\pm.090}
& .067\dd{\pm.123}
& .154\dd{\pm.104}
& .112 \\

& \scarcal{}
& .160\dd{\pm.043}
& .160\dd{\pm.064}
& .137\dd{\pm.052}
& .203\dd{\pm.042}
& .095\dd{\pm.029}
& \best{.308}\dd{\pm.164}
& \best{.333}\dd{\pm.142}
& \best{.462}\dd{\pm.171}
& \best{.232} \\

\midrule

\multirow{6}{*}{10\%}
& PPL
& .247\dd{\pm.038}
& .317\dd{\pm.054}
& .190\dd{\pm.039}
& .280\dd{\pm.049}
& .160\dd{\pm.040}
& .231\dd{\pm.154}
& \best{.333}\dd{\pm.215}
& .308\dd{\pm.133}
& .258 \\

& Min-K\%
& .253\dd{\pm.036}
& .330\dd{\pm.051}
& .213\dd{\pm.040}
& .297\dd{\pm.049}
& .170\dd{\pm.041}
& .231\dd{\pm.154}
& \best{.333}\dd{\pm.220}
& .308\dd{\pm.133}
& .267 \\

& Min-kNN
& .220\dd{\pm.037}
& \best{.387}\dd{\pm.068}
& .357\dd{\pm.062}
& \best{.480}\dd{\pm.088}
& .125\dd{\pm.028}
& .385\dd{\pm.183}
& \best{.333}\dd{\pm.229}
& .154\dd{\pm.186}
& .305 \\

& Self-Critique$^{\dagger}$
& .077\dd{\pm.018} & .093\dd{\pm.021} & .137\dd{\pm.024} & .170\dd{\pm.040}
& .100\dd{\pm.030}
& .231\dd{\pm.164}
& .067\dd{\pm.154}
& .154\dd{\pm.176}
& .128 \\

& Min-K\%++$^{\dagger}$
& .190\dd{\pm.032} & .277\dd{\pm.041} & .203\dd{\pm.041} & .223\dd{\pm.049}
& \best{.175}\dd{\pm.041}
& .077\dd{\pm.119}
& .067\dd{\pm.185}
& .154\dd{\pm.115}
& .171 \\

& \scarcal{}
& \best{.310}\dd{\pm.053}
& .327\dd{\pm.069}
& \best{.393}\dd{\pm.076}
& .427\dd{\pm.104}
& \best{.175}\dd{\pm.058}
& \best{.462}\dd{\pm.167}
& \best{.333}\dd{\pm.184}
& \best{.615}\dd{\pm.176}
& \best{.380} \\

\bottomrule
\end{tabular}}
\end{table}

% ===== 7 ANALYSIS AND ABLATIONS =============================================
\section{Analysis and Ablations}
\label{sec:analysis}

\subsection{Individual axis informativeness}
\label{sec:analysis-axes}

In \Cref{tab:axis}, we evaluate each \scar axis independently to evaluate their individual informativeness for distinguishing seen from unseen prompts during RL.  As hypothesized, our results show that no single
axis is uniformly reliable across checkpoints. At the signature level, Appendix \Cref{fig:featheat} shows that no individual signature is consistently strong across benchmarks either. The best
mean ROC-AUC of any single signature is only $\sim0.68$. 

\begin{table}[h]
\centering
\scriptsize
\setlength{\tabcolsep}{3pt}
\caption{\textbf{ROC-AUC of each axis in isolation compared with full \scarcal{}}. \textbf{Bold} marks
the best-performing \textbf{individual axis} in each column and the overall performance
of \scarcal{}.}
\label{tab:axis}
\fitwidth{%
\begin{tabular}{lccccccccc}
\toprule
Axis & \sJustRL & \sDAPO & \sSimpleRL & \sORZ & \sOLMo & \sQwenFive & \sQwenSix & \sDSAime & Mean \\
\midrule
S (Self-sharpening)
& .686 & .758 & .694 & .725 & .622 & .641 & .622 & \best{.764} & \best{.689} \\

C (Trajectory collapse)
& \best{.689} & .735 & \best{.725} & .800 & \best{.666} & .574 & .769 & .482 & .680 \\

A (Answer saturation)
& .528 & \best{.763} & .710 & \best{.808} & .653 & .646 & \best{.798} & .587 & .687 \\

R (Rollout-sharpening)
& .615 & .731 & .609 & .698 & .650 & \best{.682} & .711 & .672 & .671 \\

\midrule

\scarcal{} (All four)
& .711 & .809 & .743 & .830 & .691 & .687 & .787 & .851 & \best{.764} \\
\bottomrule
\end{tabular}}
\end{table}

While the above shows each axis is individually helpful for inferring membership, we also test whether each axis contributes beyond the remaining signatures. Specifically, we evaluate \scarcal{} after removing one axis at a time while leaving the
aggregation procedure unchanged. \Cref{tab:axis-ablation} shows that removing
any axis decreases mean ROC-AUC relative to the full \scarcal. Together with
\Cref{tab:axis}, this result confirms that the gain from \scarcal{} is not driven by one
dominant axis and that each
axis contributes complementary information.

\begin{table}[h]
\centering
\small
\setlength{\tabcolsep}{3pt}
\caption{\textbf{Leave-one-axis-out ablation of \scarcal{}}. Mean ROC-AUC is computed
across the eight model--dataset pipelines; uncertainty follows the same
bootstrap protocol as \Cref{tab:main}. $\Delta$ AUC is relative to the full
15-signature \scarcal{}.}
\label{tab:axis-ablation}
\begin{tabular}{lccc}
\toprule
Removed axis & Remaining signatures & Mean AUC & $\Delta$ AUC \\
\midrule
None (full \scarcal{}) & 15 & \best{.7636\dd{\pm.0209}} & -- \\
S (Self-sharpening)    & 10 & .7098\dd{\pm.0274} & -.0538 \\
C (Trajectory collapse) & 12 & .7486\dd{\pm.0220} & -.0150 \\
A (Answer saturation)  & 10 & .7246\dd{\pm.0221} & -.0390 \\
R (Rollout-sharpening) & 13 & .7364\dd{\pm.0255} & -.0272 \\
\bottomrule
\end{tabular}
\end{table}

\subsection{Robustness to Audit-Pool Composition}
\label{sec:analysis-pool}

\begin{figure}[h]
\centering
\includegraphics[width=0.8\textwidth]{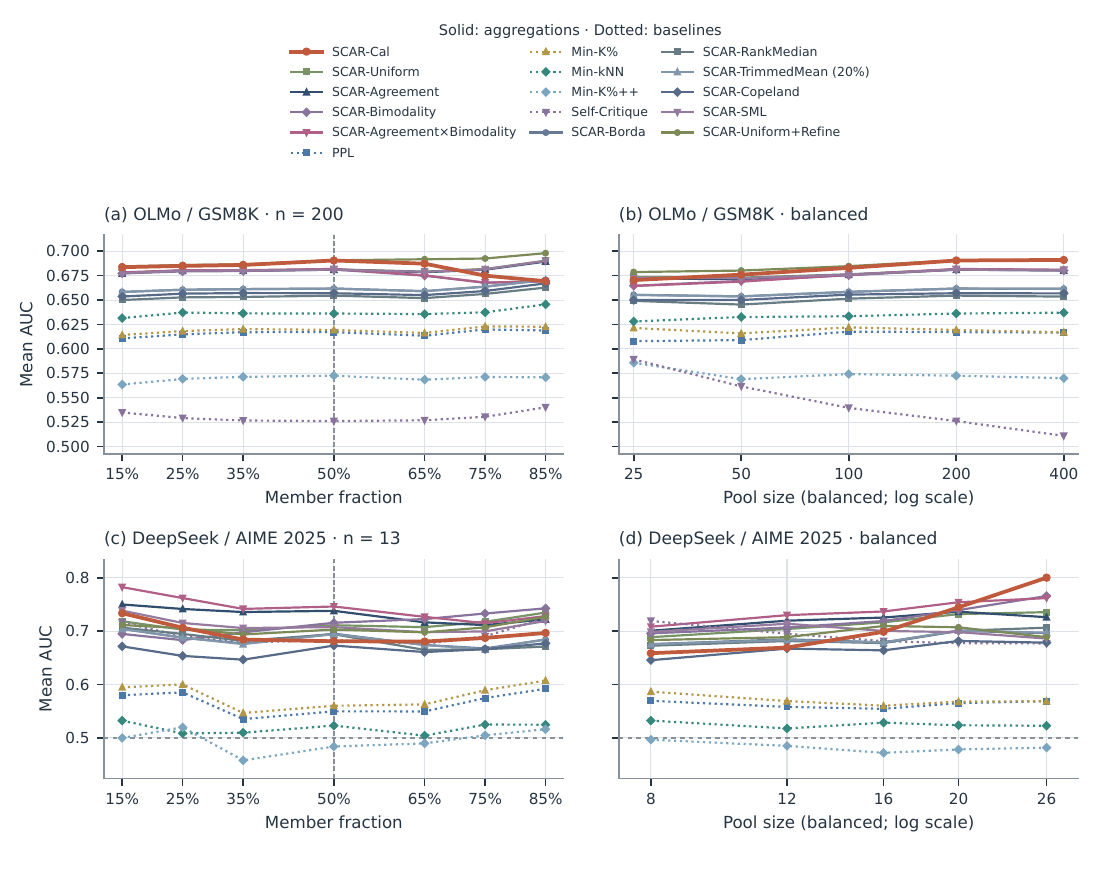}
\caption{Robustness to contamination prevalence (left) and pool size (right) on \sOLMo{} (top) and \sDSAime{} (bottom). Results are averaged over 150 sampled pools per setting.}
\label{fig:pool_robustness}
\end{figure}

Since \scarcal{} operates on an unlabeled audit pool, we examine its sensitivity to membership prevalence and pool size. \Cref{fig:pool_robustness} evaluates member fractions ranging from $15\%$ to $85\%$ and varying pool sizes on \sOLMo{} (GSM8K) and \sDSAime{} (AIME 2025). Across these settings, \scarcal{} maintains informative membership rankings without knowing the true contamination rate and generally improves as the pool size increases. These results demonstrate that SCAR's effectiveness is not restricted to balanced audit pools.

\subsection{Robustness to Prompt Formulations}
\label{sec:analysis-para}

Up until now, we have assumed a setting where explicit prompts from an existing benchmark are tested for membership inference in the unknown training set of an RLVR pipeline. However, this setting implicitly assumes that benchmark prompts may only contaminate RLVR training when directly integrated into the set of training prompts. In practice, very similar prompts to benchmark instantiations may also contaminate training sets, undermining conclusions about generalization. In this experiment, we investigate whether RL membership remains detectable when previously seen prompts are reformulated after training.

Specifically, we re-write the prompts from GSM8K using Gemini 3.5 Flash \citep{google2026gemini35flash} to generate one- and two-word edits, light, medium, and heavy paraphrases, and cover-story rewrites with fixed or resampled numbers (check Appendix~\ref{app:paraphrase-prompts} for more details). Each re-write of a prompt is sampled three times to provide a diverse set of contamination prompts. After excluding unfaithful rewrites, we retain 166 GSM8K questions valid across all conditions. Using trained checkpoint of \sOLMo{} experiment, we observe that when testing these prompts for membership inference, \scarcal{} remains informative under small lexical changes, achieving mean
ROC-AUC $0.628$ for one-word edits, but degrades under stronger reformulations,
reaching $0.507$ under heavy paraphrasing and $0.499$ for cover-story rewrites
with resampled numbers. Individual baselines likewise approach chance under strong rewrites, indicating that the rollout signals exploited by current methods are not invariant to substantial changes in prompt form. These results motivate the future development of more semantically-invariant membership signatures.

\begin{figure}[h]
\centering
\includegraphics[width=0.52\textwidth]
{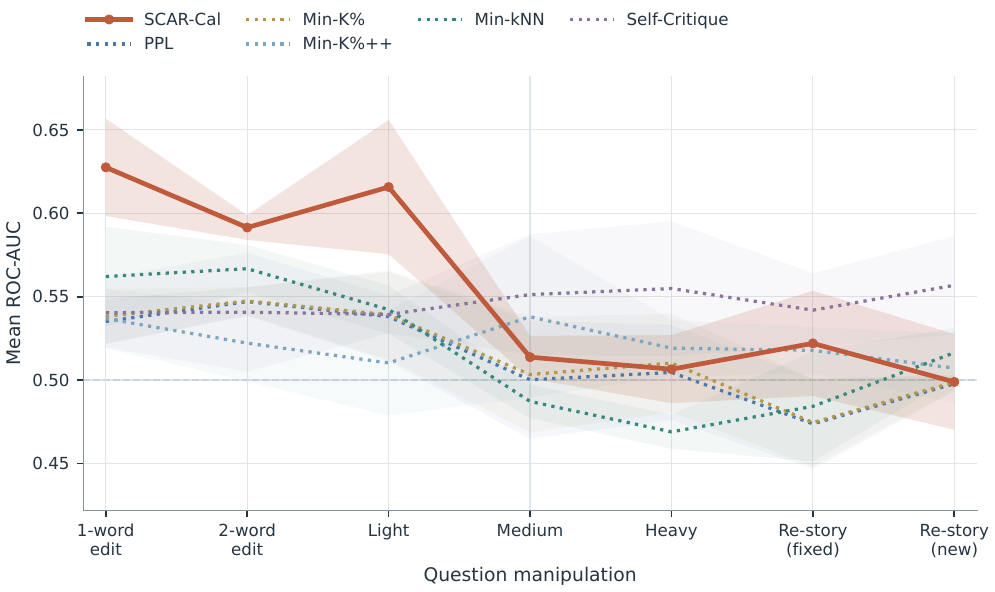}
\caption{\textbf{Robustness to Gemini prompt rewriting on \sOLMo{}}.
Curves show mean full-pool ROC-AUC across three rewrite runs, with shading
indicating $\pm1$ standard deviation across runs.}
\label{fig:para}
\end{figure}

% \subsection{Further analyses}
% \label{sec:further}
% We defer additional supporting analyses to
% Appendix~\ref{app:other-ablation}. \emph{Hyperparameter sensitivity}
% (Table~\ref{tab:hyperparam_sensitivity}) shows that \scarcal{} does not depend
% on careful tuning, with a single fixed configuration performing close to oracle
% selection. \emph{Pool robustness} (Figure~\ref{fig:pool_robustness}) shows that
% performance remains stable across a wide range of contamination rates and
% improves as the audit pool grows, indicating robustness to unknown membership
% prevalence. Finally, \emph{rollout-budget scaling} (Table~\ref{tab:budget})
% shows that additional rollouts substantially strengthen detection.

\subsection{Further Analyses}
\label{sec:further}

We provide additional analyses in Appendix~\ref{app:other-ablation}. \emph{Robustness to aggregation rules and signature selection} (Figure~\ref{fig:aggregation-analysis}) shows that combining complementary signatures improves performance across different aggregation methods and as more signatures are included. \emph{Hyperparameter sensitivity} (Table~\ref{tab:hyperparam_sensitivity}) shows that a fixed \scarcal{} remains stable over different hyperparameter selections. Finally, \emph{rollout-budget scaling} (Table~\ref{tab:budget}) shows that increasing the number of sampled rollouts improves membership detection.

\section{Conclusion}
\label{sec:conclusion}
We study RL-stage membership inference for reasoning models and show that
training exposure leaves a heterogeneous signature across the rollout
distribution. \scar{} captures this through four complementary axes and
membership-label-free aggregation, improving robustness over individual
signatures across eight RL pipelines. Controlled
training dynamics further show that the separation between members and non-members emerges
during RL. These results suggest that reliable RL auditing benefits from
combining complementary rollout signatures rather than relying on a single
signature. Limitations are discussed in Appendix~\ref{app:limitations}.

\clearpage

\section{Acknowledgements}
We thank Clara Meister for helpful discussions and feedback on our manuscript. We also gratefully acknowledge support from the Swiss National Science Foundation (grant no. 215390), the AI2050 program at Schmidt Sciences (grant no. G-25-69783), Sony Group Corporation, and the Swiss National Supercomputing Centre (CSCS) through an infrastructure engineering and development project. This project is also funded by the European Union (ERC, RESPECT-LM, 101222478). Views and opinions expressed are however those of the authors only and do not necessarily reflect those of the European Union or the European Research Council Executive Agency. Neither the European Union nor the granting authority can be held responsible for them. Finally, this research was supported by Google.org and the Google Cloud Research Credits program as part of the Gemini Academic Program.

% % % ===== STATEMENTS ===========================================================
% % % ---- end of the 9-page main text; the statements below do not count toward it ----
% \phantomsection\label{end:main}
% \subsection*{AI Use Statement}
% We used generative AI tools to assist with drafting, editing, and improving the
% clarity of the manuscript. Gemini 3.5 Flash was used to generate
% the prompt reformulations evaluated in our paraphrasing robustness experiment,
% as described in \Cref{sec:analysis-para}. Apart from these explicitly reported
% prompt transformations, no AI-generated examples, labels, or evaluation data
% were used in the experiments. All methodological choices, experimental design,
% analysis, and interpretation were carried out and verified by the authors.

% \subsection*{Reproducibility statement}
% We provide complete signature definitions, aggregation details, training
% hyperparameters, dataset construction procedures, and prompt-rewriting protocols
% in the appendices. All experiments use fixed signature definitions and aggregation
% settings across model--dataset pairs to support direct reproduction of the
% reported results.

\bibliographystyle{iclr2027_conference}
\bibliography{references}

@article{zhang2026minknn,
  title={Detecting RLVR Training Data via Structural Convergence of Reasoning},
  author={Zhang, Hongbo and Yang, Yue and Yan, Jianhao and Bao, Guangsheng and Zhang, Yue},
  journal={arXiv preprint arXiv:2602.11792},
  year={2026}
}

@inproceedings{tao2025selfcritique,
  title={Detecting data contamination from reinforcement learning post-training for large language models},
  author={Tao, Yongding and Wang, Tian and Dong, Yihong and Liu, Huanyu and Zhang, Kechi and XiaoLong, Hu and Li, Ge},
  booktitle={International Conference on Learning Representations},
  volume={2026},
  pages={104568--104590},
  year={2026}
}

@inproceedings{shokri2017membership,
  title={Membership inference attacks against machine learning models},
  author={Shokri, Reza and Stronati, Marco and Song, Congzheng and Shmatikov, Vitaly},
  booktitle={2017 IEEE symposium on security and privacy (SP)},
  pages={3--18},
  year={2017},
  organization={IEEE}
}

@inproceedings{yeom2018privacy,
  title={Privacy risk in machine learning: Analyzing the connection to overfitting},
  author={Yeom, Samuel and Giacomelli, Irene and Fredrikson, Matt and Jha, Somesh},
  booktitle={2018 IEEE 31st computer security foundations symposium (CSF)},
  pages={268--282},
  year={2018},
  organization={IEEE}
}

@inproceedings{carlini2022lira,
  title={Membership inference attacks from first principles},
  author={Carlini, Nicholas and Chien, Steve and Nasr, Milad and Song, Shuang and Terzis, Andreas and Tramer, Florian},
  booktitle={2022 IEEE symposium on security and privacy (SP)},
  pages={1897--1914},
  year={2022},
  organization={IEEE}
}

@inproceedings{shi2024mink,
  title={Detecting pretraining data from large language models},
  author={Shi, Weijia and Ajith, Anirudh and Xia, Mengzhou and Huang, Yangsibo and Liu, Daogao and Blevins, Terra and Chen, Danqi and Zettlemoyer, Luke},
  booktitle={International Conference on Learning Representations},
  volume={2024},
  pages={51826--51843},
  year={2024}
}

@inproceedings{zhang2025minkpp,
  title={Min-k\%++: Improved baseline for pre-training data detection from large language models},
  author={Zhang, Jingyang and Sun, Jingwei and Yeats, Eric and Ouyang, Yang and Kuo, Martin and Zhang, Jianyi and Yang, Hao and Li, Hai},
  booktitle={International Conference on Learning Representations},
  volume={2025},
  pages={64845--64862},
  year={2025}
}

@inproceedings{mattern2023neighborhood,
  title={Membership inference attacks against language models via neighbourhood comparison},
  author={Mattern, Justus and Mireshghallah, Fatemehsadat and Jin, Zhijing and Sch{\"o}lkopf, Bernhard and Sachan, Mrinmaya and Berg-Kirkpatrick, Taylor},
  booktitle={Findings of the Association for Computational Linguistics: ACL 2023},
  pages={11330--11343},
  year={2023}
}

@article{duan2024membership,
  title={Do membership inference attacks work on large language models?},
  author={Duan, Michael and Suri, Anshuman and Mireshghallah, Niloofar and Min, Sewon and Shi, Weijia and Zettlemoyer, Luke and Tsvetkov, Yulia and Choi, Yejin and Evans, David and Hajishirzi, Hannaneh},
  journal={arXiv preprint arXiv:2402.07841},
  year={2024}
}

@article{maini2024dataset,
  title={LLM Dataset Inference: Did you train on my dataset?},
  author={Maini, Pratyush and Jia, Hengrui and Papernot, Nicolas and Dziedzic, Adam},
  journal={Advances in Neural Information Processing Systems},
  volume={37},
  pages={124069--124092},
  year={2024}
}

@inproceedings{oren2024proving,
  title={Proving test set contamination in black-box language models},
  author={Oren, Yonatan and Meister, Nicole and Chatterji, Niladri and Ladhak, Faisal and Hashimoto, Tatsunori},
  booktitle={International Conference on Learning Representations},
  volume={2024},
  pages={16354--16372},
  year={2024}
}

@inproceedings{golchin2024timetravel,
  title={Time travel in llms: Tracing data contamination in large language models},
  author={Golchin, Shahriar and Surdeanu, Mihai},
  booktitle={International Conference on Learning Representations},
  volume={2024},
  pages={43008--43029},
  year={2024}
}

@inproceedings{sainz2023nlp,
  title={NLP evaluation in trouble: On the need to measure LLM data contamination for each benchmark},
  author={Sainz, Oscar and Campos, Jon and Garc{\'\i}a-Ferrero, Iker and Etxaniz, Julen and de Lacalle, Oier Lopez and Agirre, Eneko},
  booktitle={Findings of the Association for Computational Linguistics: EMNLP 2023},
  pages={10776--10787},
  year={2023}
}

@article{yang2023rethinking,
  title={Rethinking benchmark and contamination for language models with rephrased samples},
  author={Yang, Shuo and Chiang, Wei-Lin and Zheng, Lianmin and Gonzalez, Joseph E and Stoica, Ion},
  journal={arXiv preprint arXiv:2311.04850},
  year={2023}
}

@article{xu2024benchmarking,
  title={Benchmark data contamination of large language models: A survey},
  author={Xu, Cheng and Guan, Shuhao and Greene, Derek and Kechadi, M and others},
  journal={arXiv preprint arXiv:2406.04244},
  year={2024}
}

@article{shao2024deepseekmath,
  title={Deepseekmath: Pushing the limits of mathematical reasoning in open language models},
  author={Shao, Zhihong and Wang, Peiyi and Zhu, Qihao and Xu, Runxin and Song, Junxiao and Bi, Xiao and Zhang, Haowei and Zhang, Mingchuan and Li, YK and Wu, Yang and others},
  journal={arXiv preprint arXiv:2402.03300},
  year={2024}
}

@article{deepseek2025r1,
  title={Deepseek-r1: Incentivizing reasoning capability in llms via reinforcement learning},
  author={Guo, Daya and Yang, Dejian and Zhang, Haowei and Song, Junxiao and Wang, Peiyi and Zhu, Qihao and Xu, Runxin and Zhang, Ruoyu and Ma, Shirong and Bi, Xiao and others},
  journal={arXiv preprint arXiv:2501.12948},
  year={2025}
}

@article{lambert2024tulu3,
  title={Tulu 3: Pushing frontiers in open language model post-training},
  author={Lambert, Nathan and Morrison, Jacob and Pyatkin, Valentina and Huang, Shengyi and Ivison, Hamish and Brahman, Faeze and Miranda, Lester James V and Liu, Alisa and Dziri, Nouha and Lyu, Shane and others},
  journal={arXiv preprint arXiv:2411.15124},
  year={2024}
}

@article{yu2025dapo,
  title={DAPO: An Open-Source LLM Reinforcement Learning System at Scale},
  author={Qiying Yu and Zheng Zhang and Ruofei Zhu and Yufeng Yuan and Xiaochen Zuo and Yu Yue and Tian-Tian Fan and Gaohong Liu and Lingjun Liu and Xin Liu and Haibin Lin and Zhiqi Lin and Bole Ma and Guangming Sheng and Yuxuan Tong and Chi Zhang and Mofan Zhang and Wang Zhang and Hang Zhu and Jinhua Zhu and Jiaze Chen and Jiangjie Chen and Chengyi Wang and Honglin Yu and Weinan Dai and Yuxuan Song and Xiang Wei and Haodong Zhou and Jingjing Liu and Wei Ma and Ya-Qin Zhang and Lin Yan and Mu Qiao and Yong-Xu Wu and Mingxuan Wang},
  journal={ArXiv},
  year={2025},
  volume={abs/2503.14476},
  url={https://api.semanticscholar.org/CorpusID:277104124}
}

@article{zeng2025simplerl,
  title={Simplerl-zoo: Investigating and taming zero reinforcement learning for open base models in the wild},
  author={Zeng, Weihao and Huang, Yuzhen and Liu, Qian and Liu, Wei and He, Keqing and Ma, Zejun and He, Junxian},
  journal={arXiv preprint arXiv:2503.18892},
  year={2025}
}

@article{hu2025orz,
  title={Open-Reasoner-Zero: An Open Source Approach to Scaling Up Reinforcement Learning on the Base Model},
  author={Jingcheng Hu and Yinmin Zhang and Qi Han and Daxin Jiang and Xiangyu Zhang and Heung-Yeung Shum},
  journal={ArXiv},
  year={2025},
  volume={abs/2503.24290},
  url={https://api.semanticscholar.org/CorpusID:277468189}
}

@article{yue2025passk,
  title={Does Reinforcement Learning Really Incentivize Reasoning Capacity in LLMs Beyond the Base Model?},
  author={Yang Yue and Zhiqin Chen and Rui Lu and Andrew Zhao and Zhaokai Wang and Shiji Song and Gao Huang},
  journal={ArXiv},
  year={2025},
  volume={abs/2504.13837},
  url={https://api.semanticscholar.org/CorpusID:277940134}
}

@article{wang2025forking,
  title={Beyond the 80/20 Rule: High-Entropy Minority Tokens Drive Effective Reinforcement Learning for LLM Reasoning},
  author={Shenzhi Wang and Le Yu and Chang Gao and Chujie Zheng and Shixuan Liu and Rui Lu and Kai Dang and Xiong-Hui Chen and Jianxin Yang and Zhen-Ru Zhang and Yuqiong Liu and An Yang and Andrew Zhao and Yang Yue and Shiji Song and Bo-Wen Yu and Gao Huang and Junyang Lin},
  journal={ArXiv},
  year={2025},
  volume={abs/2506.01939},
  url={https://api.semanticscholar.org/CorpusID:279119146}
}

@article{cui2025entropy,
  title={The entropy mechanism of reinforcement learning for reasoning language models},
  author={Cui, Ganqu and Zhang, Yuchen and Chen, Jiacheng and Yuan, Lifan and Wang, Zhi and Zuo, Yuxin and Li, Haozhan and Fan, Yuchen and Chen, Huayu and Chen, Weize and others},
  journal={arXiv preprint arXiv:2505.22617},
  year={2025}
}

@article{wang2023selfconsistency,
  title={Self-consistency improves chain of thought reasoning in language models},
  author={Wang, Xuezhi and Wei, Jason and Schuurmans, Dale and Le, Quoc and Chi, Ed and Narang, Sharan and Chowdhery, Aakanksha and Zhou, Denny},
  journal={arXiv preprint arXiv:2203.11171},
  year={2022}
}

@article{cobbe2021gsm8k,
  title={Training verifiers to solve math word problems},
  author={Cobbe, Karl and Kosaraju, Vineet and Bavarian, Mohammad and Chen, Mark and Jun, Heewoo and Kaiser, Lukasz and Plappert, Matthias and Tworek, Jerry and Hilton, Jacob and Nakano, Reiichiro and others},
  journal={arXiv preprint arXiv:2110.14168},
  year={2021}
}

@article{numina2024math,
  title={Numinamath: The largest public dataset in ai4maths with 860k pairs of competition math problems and solutions},
  author={Li, Jia and Beeching, Edward and Tunstall, Lewis and Lipkin, Ben and Soletskyi, Roman and Huang, Shengyi and Rasul, Kashif and Yu, Longhui and Jiang, Albert Q and Shen, Ziju and others},
  journal={Hugging Face repository},
  volume={13},
  number={9},
  pages={9},
  year={2024}
}

@article{olmo2024two,
  title={2 OLMo 2 Furious},
  author={OLMo, Team and Walsh, Pete and Soldaini, Luca and Groeneveld, Dirk and Lo, Kyle and Arora, Shane and Bhagia, Akshita and Gu, Yuling and Huang, Shengyi and Jordan, Matt and others},
  journal={arXiv preprint arXiv:2501.00656},
  year={2024}
}

@article{yang2024qwen25math,
  title={Qwen2. 5-math technical report: Toward mathematical expert model via self-improvement},
  author={Yang, An and Zhang, Beichen and Hui, Binyuan and Gao, Bofei and Yu, Bowen and Li, Chengpeng and Liu, Dayiheng and Tu, Jianhong and Zhou, Jingren and Lin, Junyang and others},
  journal={arXiv preprint arXiv:2409.12122},
  year={2024}
}

@misc{vonwerra2020trl,
  title   = {{TRL: Transformers Reinforcement Learning}},
  author  = {von Werra, Leandro and Belkada, Younes and Tunstall, Lewis and Beeching, Edward and Thrush, Tristan and Lambert, Nathan and Huang, Shengyi and Rasul, Kashif and Gallouédec, Quentin},
  license = {Apache-2.0},
  url     = {https://github.com/huggingface/trl},
  year    = {2020}
}

@article{ledoit2004wellconditioned,
title = {A well-conditioned estimator for large-dimensional covariance matrices},
journal = {Journal of Multivariate Analysis},
volume = {88},
number = {2},
pages = {365-411},
year = {2004},
issn = {0047-259X},
doi = {https://doi.org/10.1016/S0047-259X(03)00096-4},
url = {https://www.sciencedirect.com/science/article/pii/S0047259X03000964},
author = {Olivier Ledoit and Michael Wolf}
}

@article{fisher1936discriminant,
  title={The use of multiple measurements in taxonomic problems},
  author={Fisher, Ronald A},
  journal={Annals of eugenics},
  volume={7},
  number={2},
  pages={179--188},
  year={1936},
  publisher={Wiley Online Library}
}

@article{mahrooghi2026goldilocks,
  title={Goldilocks rl: Tuning task difficulty to escape sparse rewards for reasoning},
  author={Mahrooghi, Ilia and Lotfi, Aryo and Abbe, Emmanuel},
  journal={arXiv preprint arXiv:2602.14868},
  year={2026}
}

@inproceedings{xie2024recall,
  title={Recall: Membership inference via relative conditional log-likelihoods},
  author={Xie, Roy and Wang, Junlin and Huang, Ruomin and Zhang, Minxing and Ge, Rong and Pei, Jian and Gong, Neil Zhenqiang and Dhingra, Bhuwan},
  booktitle={Proceedings of the 2024 Conference on Empirical Methods in Natural Language Processing},
  pages={8671--8689},
  year={2024}
}

@inproceedings{meeus2024neurons,
  title={Did the neurons read your book? document-level membership inference for large language models},
  author={Meeus, Matthieu and Jain, Shubham and Rei, Marek and de Montjoye, Yves-Alexandre},
  booktitle={33rd USENIX Security Symposium (USENIX Security 24)},
  pages={2369--2385},
  year={2024}
}

@inproceedings{zhang2024pacost,
  title={PaCoST: Paired confidence significance testing for benchmark contamination detection in large language models},
  author={Zhang, Huixuan and Lin, Yun and Wan, Xiaojun},
  booktitle={Findings of the Association for Computational Linguistics: EMNLP 2024},
  pages={1794--1809},
  year={2024}
}

@inproceedings{jin2026entropy,
  title={Revisiting entropy in reinforcement learning for large reasoning models},
  author={Jin, Renren and Gao, Pengzhi and Ren, Yuqi and Han, Zhuowen and Zhang, Tongxuan and Huang, Wuwei and Liu, Wei and Luan, Jian and Xiong, Deyi},
  booktitle={Findings of the Association for Computational Linguistics: ACL 2026},
  pages={25300--25322},
  year={2026}
}

@inproceedings{jang2026badapples,
  title={A Few Bad Apples Spoil the Bunch: Preventing Global Entropy Collapse Driven by a Small Set of Tokens in LLM Reasoning},
  author={Jang, Jaeeun and Lee, Hansle and Kim, Sangmin},
  booktitle={Findings of the Association for Computational Linguistics: ACL 2026},
  pages={13134--13154},
  year={2026}
}

@article{he2025justrl,
  title={Justrl: Scaling a 1.5 b llm with a simple rl recipe},
  author={He, Bingxiang and Qu, Zekai and Liu, Zeyuan and Chen, Yinghao and Zuo, Yuxin and Qian, Cheng and Zhang, Kaiyan and Chen, Weize and Xiao, Chaojun and Cui, Ganqu and others},
  journal={arXiv preprint arXiv:2512.16649},
  year={2025}
}

@article{qwen2024qwen25,
      title={Qwen2.5 Technical Report}, 
      author={An Yang and Baosong Yang and Binyuan Hui and Bo Zheng and Bowen Yu and Chang Zhou and Chengpeng Li and Chengyuan Li and Dayiheng Liu and Fei Huang and Guanting Dong and Haoran Wei and Huan Lin and Jialong Tang and Jialin Wang and Jian Yang and Jianhong Tu and Jianwei Zhang and Jianxin Yang and Jiaxi Yang and Jingren Zhou and Jinze Bai and Jinzheng He and Junyang Lin and Kai Dang and Keming Lu and Keqin Bao and Kexin Yang and Le Yu and Mei Li and Mingfeng Xue and Pei Zhang and Qin Zhu and Rui Men and Runxin Xu and Tianhao Li and Tianyu Liu and Wang Fan and Wenbin Ge and Xiaodong Deng and Xiaohuan Zhou and Xingzhang Ren and Xinyu Zhang and Xinyuan Li and Yang Fan and Yang Tan and Yu Wan and Yuze Gao and Yuqiang Xie and Zekun Wang and Zengmao Wang and Zhihao Xiang and Zhitang Li and Zhiyuan Gao and Zhiyuan Xu and Zick Ye},
      journal={arXiv preprint arXiv:2412.15115},
      year={2024},
      url={https://arxiv.org/abs/2412.15115}
}

@misc{google2026gemini35flash,
  author       = {{Google DeepMind}},
  title        = {Gemini 3.5 Flash Model Card},
  year         = {2026},
  month        = {may},
  howpublished = {\url{https://deepmind.google/models/model-cards/gemini-3-5-flash/}},
  note         = {Accessed: 2026-09-24}
}

@article{parisi2014spectral,
  title={Ranking and combining multiple predictors without labeled data},
  author={Parisi, Fabio and Strino, Francesco and Nadler, Boaz and Kluger, Yuval},
  journal={Proceedings of the National Academy of Sciences},
  volume={111},
  number={4},
  pages={1253--1258},
  year={2014},
  publisher={National Academy of Sciences}
}

@book{cohen1988power,
  title={Statistical power analysis for the behavioral sciences},
  author={Cohen, Jacob},
  year={2013},
  publisher={routledge}
}

\clearpage

\appendix
% ===== A SIGNATURES ===========================================================
\section{The 15 signatures in full}

\label{app:features}

\subsection{Notation} \label{app:notations}
For each candidate question $q$, we draw $N$ independent rollouts
\(
u^1,\ldots,u^N \sim \pi_\theta(\cdot \mid q).
\)
Rollout $i$ contains tokens $x^i_1,\ldots,x^i_{T_i}$ with sampled
log-probabilities
\(
\ell^i_t =
\log \pi_\theta(x^i_t \mid q,x^i_{<t}),
\)
decoded response $r_i$, and verifier outcome
\(
c_i = \mathbf{1}[g(u_i) \equiv a^\star_q],
\)
where function $g$ extracts the final answer of $u_i$. We write $L_i = (\ell^i_t)_{t=1}^{T_i}$, $\bar L_i$ for its mean, and
$\hat p_q = N^{-1}\sum_i c_i$ for the rollout pass rate.

For a sequence $v=(v_1,\ldots,v_T)$ with ordered entries
$v_{(1)}\le\cdots\le v_{(T)}$, we define $\operatorname{mink}_k(v)$ following
\citet{shi2024mink} as
\(
\operatorname{mink}_k(v)
=
\frac{1}{m}\sum_{j=1}^{m} v_{(j)},
\)
where \(m=\left\lceil \frac{kT}{100}\right\rceil,\)
i.e., the mean of the lowest $k\%$ of entries in $v$. We further let
$d_{ij}\in[0,1]$ denote the normalized Levenshtein distance between rollout texts
$r_i$ and $r_j$.
\Cref{tab:allfeats} defines the 15 signatures. We use the fixed hyperparameters
$\tau_{\mathrm{low}}=-2$ for low-probability tokens,
$\tau_{\mathrm{high}}=-0.01$ for near-certain tokens, and
$\tau_{\mathrm{dist}}=0.30$ for the representative-text cluster radius.
We further define $T_{\min}=\min_i T_i$,
$h_i=\max(1,\lceil T_i/4\rceil)$, and let $Q_p$ denote the $p$th percentile.
The representative rollout is the medoid
$m=\arg\min_i\sum_{j\ne i}d_{ij}$.
Token entropy $\hat H_t$ is computed from the empirical distribution of sampled
token IDs across rollouts at position $t$. Final answers are extracted from the full responses, with
$\hat p_{\mathrm{ans}}$ denoting their empirical distribution.
We define
$a_{\mathrm{mode}}=\arg\max_a \hat p_{\mathrm{ans}}(a)$ as the modal answer,
and let $a_{(1)}$ and $a_{(2)}$ denote the most and second-most frequent
answers, respectively. Finally,
\(
v_i
=
\frac{1}{T_i}\sum_t
\mathbf{1}[\ell^i_t>\tau_{\mathrm{high}}]
\)
denotes the fraction of near-certain tokens in rollout $i$.

\begin{table}[h]
\centering
\scriptsize
\setlength{\tabcolsep}{3pt}
\caption{The 15 signatures used by \scar{}.}
\label{tab:allfeats}
\begin{tabular}{lp{0.30\textwidth}p{0.52\textwidth}}
\toprule
Axis & Signature & Definition\\
\midrule
\multirow{5}{*}{S}
 & Raw lower tail
 & $\frac1N\sum_i\operatorname{mink}_{20}(L_i)$ \\

 & Low-likelihood token rate
 & $-\frac1N\sum_i\frac1{T_i}\sum_t
    \mathbf{1}[\ell^i_t<\tau_{\mathrm{low}}]$ \\

 & Median token likelihood
 & $\frac1N\sum_i\operatorname{median}(L_i)$ \\

 & Final-quarter token likelihood
 & $\frac1N\sum_i\frac1{h_i}
    \sum_{t=T_i-h_i+1}^{T_i}\ell^i_t$ \\

 & Within-rollout likelihood IQR
 & $-\frac1N\sum_i
    \bigl(Q_{75}(L_i)-Q_{25}(L_i)\bigr)$ \\

\midrule
\multirow{3}{*}{C}
 & Closest-pair similarity
 & $-\min_{i\ne j}d_{ij}$ \\

 & Aligned-token entropy
 & $-\frac1{T_{\min}}\sum_{t=1}^{T_{\min}}\hat H_t$ \\

 & Representative-text cluster share
 & $\frac1{N-1}\sum_{j\ne m}
    \mathbf{1}[d_{mj}<\tau_{\mathrm{dist}}]$ \\

\midrule
\multirow{5}{*}{A}
 & Pass rate
 & $\hat p$ \\

 & Solved at least once
 & $\mathbf{1}[\hat p>0]$ \\

 & Solved every time
 & $\mathbf{1}[\hat p=1]$ \\

 & Correct modal-answer share
 & $\hat p_{\mathrm{ans}}(a_{\mathrm{mode}})
    \,\mathbf{1}[a_{\mathrm{mode}}\text{ is correct}]$ \\

 & Modal-answer separation
 & $\hat p_{\mathrm{ans}}(a_{(1)})
    -\hat p_{\mathrm{ans}}(a_{(2)})$ \\

\midrule
\multirow{2}{*}{R}
 & Mean-likelihood max--median gap
 & $-\bigl(\max_i\bar L_i-\operatorname{median}_i\bar L_i\bigr)$ \\

 & Near-certain token-rate MAD
 & $-\operatorname{median}_i
    \lvert v_i-\operatorname{median}_j v_j\rvert$ \\

\bottomrule
\end{tabular}
\end{table}

\clearpage
\subsection{Signature dynamics throughout GSM8K training}
\label{app:feature-dynamics}

\begin{figure}[t]
\centering
\includegraphics[width=0.48\textwidth]{figures/gsm8k_feature_S_mink20.pdf}\hfill
\includegraphics[width=0.48\textwidth]{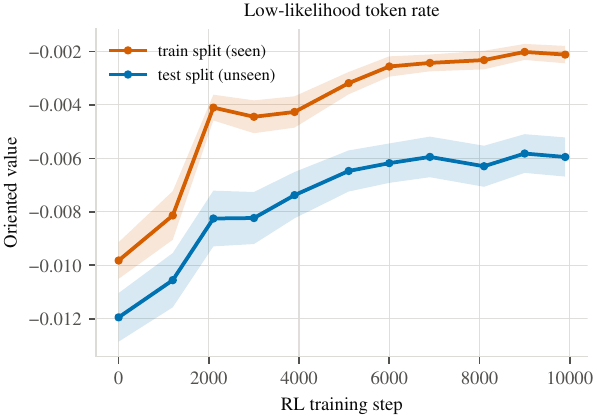}\\[0.5em]
\includegraphics[width=0.48\textwidth]{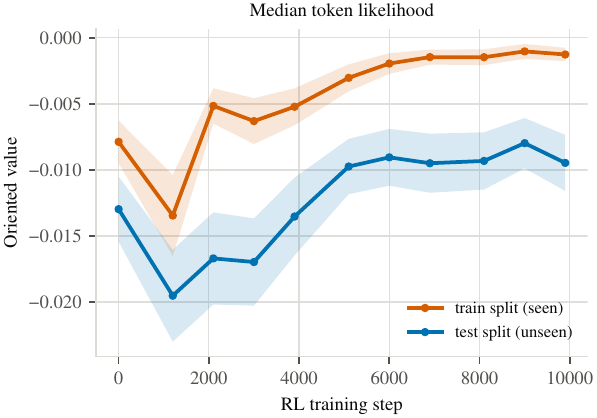}\hfill
\includegraphics[width=0.48\textwidth]{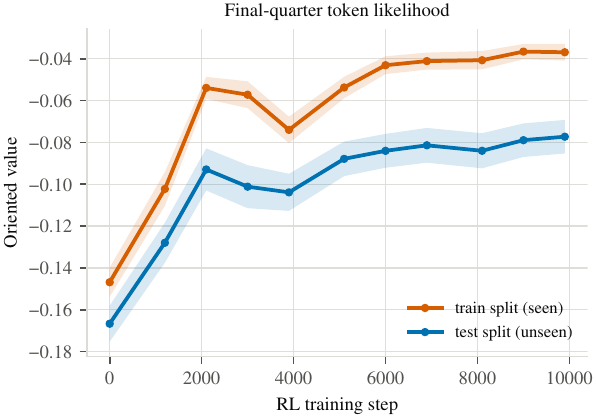}\\[0.5em]
\includegraphics[width=0.48\textwidth]{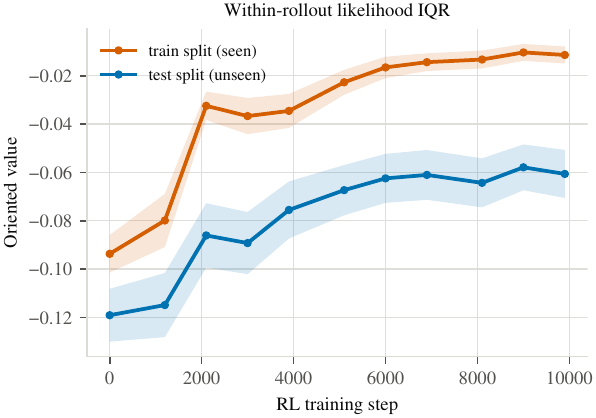}
\caption{\textbf{Self-sharpening throughout GSM8K training.}
The five panels use the exact S signatures in \Cref{tab:allfeats}. Orange denotes
seen prompts and blue unseen prompts; bands show $\pm1$ standard error across
questions with $N=16$ rollouts each. The lower tail, low-likelihood token rate,
median, final quarter, and likelihood IQR describe distinct parts of the
confidence profile.}
\label{fig:gsm8k-features-s}
\end{figure}

\begin{figure}[t]
\centering
\includegraphics[width=0.48\textwidth]{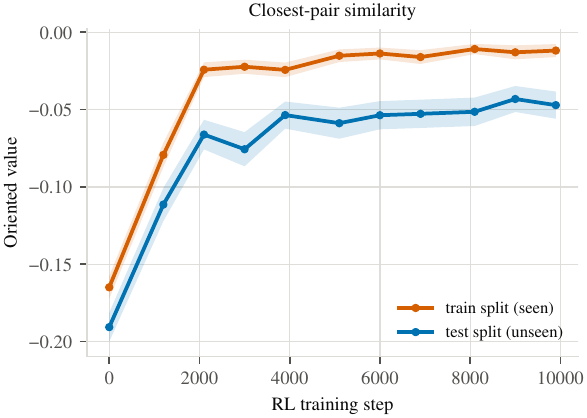}\hfill
\includegraphics[width=0.48\textwidth]{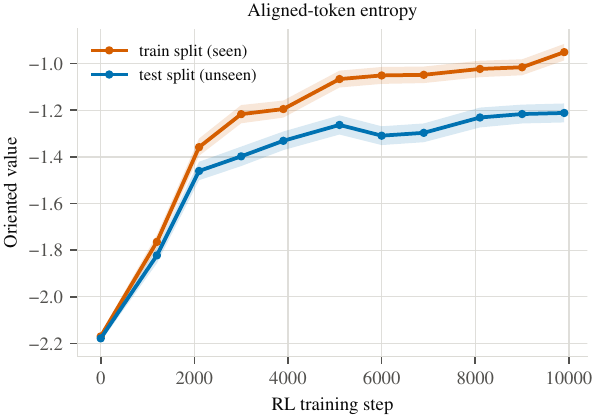}\\[0.5em]
\includegraphics[width=0.48\textwidth]{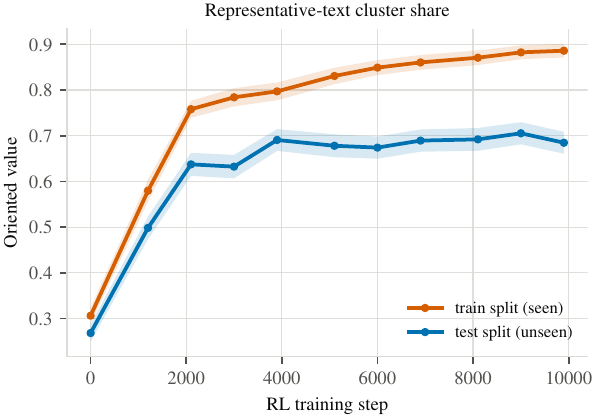}
\caption{\textbf{Trajectory collapse throughout GSM8K training.}
The three panels use the C signatures in \Cref{tab:allfeats}; means and bands
follow \Cref{fig:gsm8k-features-s}. Closest-pair similarity measures the nearest
repetition, Aligned-token entropy measures branching at token positions, and
Representative-text cluster share measures the fraction within distance
$0.30$ of the medoid. Together they distinguish one repeated path from broader
concentration of the rollout group.}
\label{fig:gsm8k-features-c}
\end{figure}

\begin{figure}[t]
\centering
\includegraphics[width=0.48\textwidth]{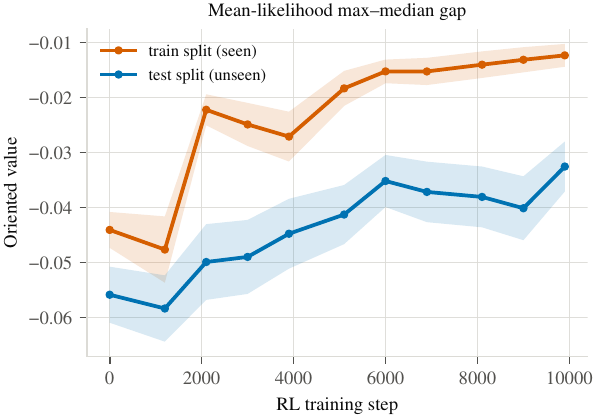}\hfill
\includegraphics[width=0.48\textwidth]{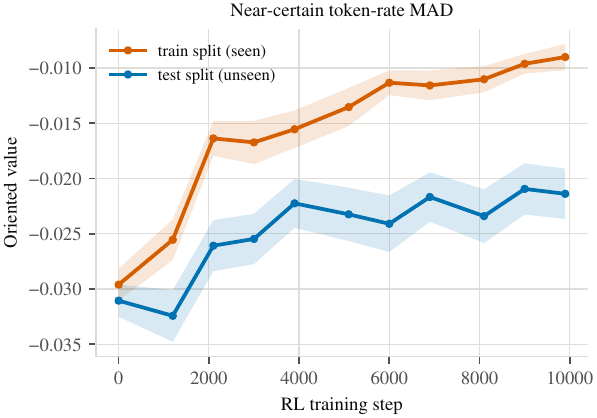}
\caption{\textbf{Across-rollout consistency throughout GSM8K training.}
The two panels use the R signatures in \Cref{tab:allfeats}; means and bands
follow \Cref{fig:gsm8k-features-s}. Mean-likelihood max--median gap compares the
most confident and typical rollout, while Near-certain token-rate MAD measures
dispersion around the median near-certain token rate. Both retain the negative
orientation specified in the signature table, so higher values indicate more
consistent generations.}
\label{fig:gsm8k-features-r}
\end{figure}

\begin{figure}[t]
\centering
\includegraphics[width=0.48\textwidth]{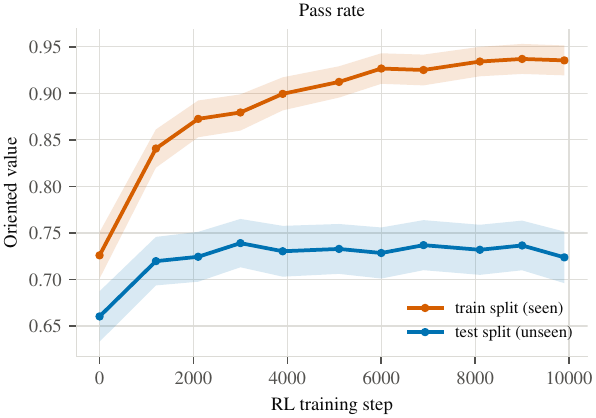}\hfill
\includegraphics[width=0.48\textwidth]{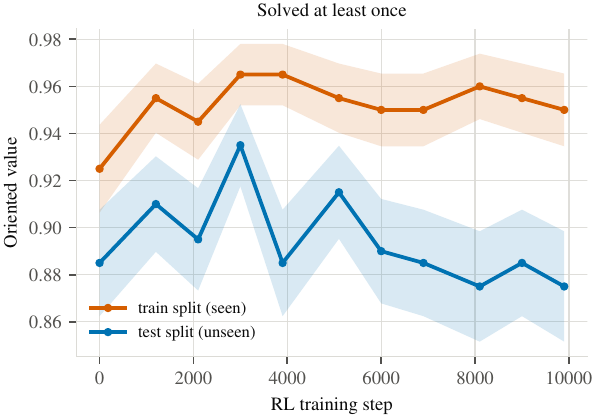}\\[0.5em]
\includegraphics[width=0.48\textwidth]{figures/gsm8k_feature_A_allcorrect.pdf}\hfill
\includegraphics[width=0.48\textwidth]{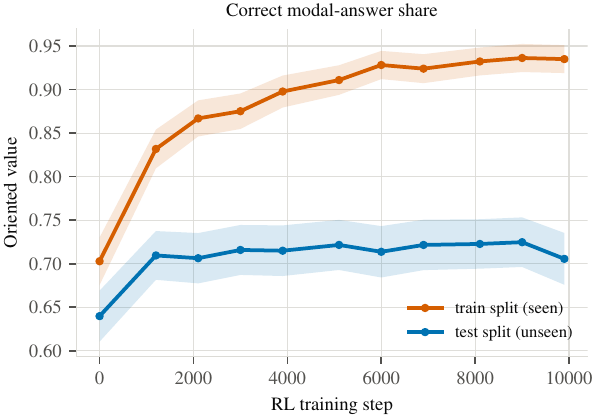}\\[0.5em]
\includegraphics[width=0.48\textwidth]{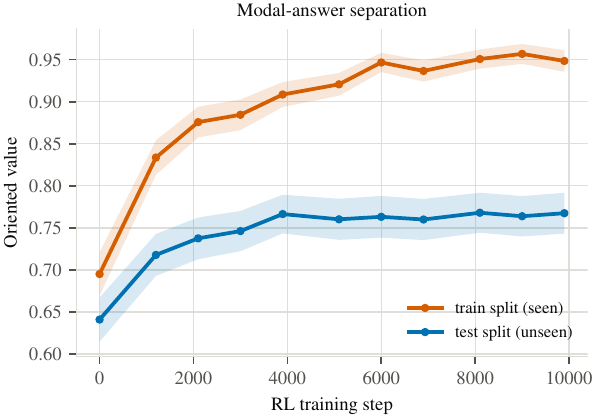}
\caption{\textbf{Answer saturation throughout GSM8K training.}
The five panels use the A signatures in \Cref{tab:allfeats}; means and bands
follow \Cref{fig:gsm8k-features-s}. Average success, any success, complete success,
correct modal-answer share, and modal-answer separation capture different
aspects of the final-answer distribution. These signatures distinguish
occasional correct solutions from concentration on a correct answer, and
complement the path-based signatures in \Cref{fig:gsm8k-features-c}.}
\label{fig:gsm8k-features-a}
\end{figure}

\paragraph{Experiment and interpretation.}
We follow OLMo-2-0425-1B-Instruct \citep{olmo2024two} during GRPO training on GSM8K at steps
$0,1200,2100,3000,3900,5100,6000,6900,8100,9000,9900$.
Each checkpoint is evaluated on 200 questions from the seen training split and
200 from the unseen test split, using $N=16$ rollouts per question. Step~0 is the
matched untuned policy. \Cref{fig:gsm8k-features-s,fig:gsm8k-features-c,fig:gsm8k-features-a,fig:gsm8k-features-r}
show all 15 signatures in \Cref{tab:allfeats}, using the same definitions and names:
five S, three C, five A, and two R signatures. 

We use GSM8K for this training-dynamics analysis because its dense training split provides enough repeatedly exposed prompts to estimate smooth checkpoint-level trends. In the AIME runs, only 15 competition problems are embedded in a much larger NuminaMath training mixture, so checkpoint-level estimates for the benchmark subset are considerably noisier.

Curves show split means and $\pm1$ standard error across questions. A change shared by both
splits can reflect general improvement; separation between their curves is the
membership-relevant observation. The bands describe uncertainty in each mean,
not variation across independent training runs or a hypothesis test.

\paragraph{Confidence develops differently on seen prompts.}
\Cref{fig:gsm8k-features-s} compares the lower tail, frequency of unlikely
tokens, typical likelihood, likelihood near completion, and the spread of the
central half of token likelihoods. These signatures distinguish increased
confidence from a reduction in uncertain decisions or dispersion. At the final
checkpoint, the low-likelihood token rate is $0.00212$ on seen prompts
versus $0.00595$ on unseen prompts. Raw lower-tail likelihood is
$-0.204$ versus $-0.358$. Their different summaries of the same
likelihood profile explain why retaining both a level and an uncertainty rate
can be useful; they need not rank every question identically.

\clearpage

\paragraph{Concentration extends beyond one repeated solution.}
\Cref{fig:gsm8k-features-c} asks whether trajectories contain a close pair,
whether token choices branch at aligned positions, and whether many rollouts
lie close to the group's representative text. At step~9900, closest-pair
distance is $0.012$ on seen prompts and $0.047$ on unseen prompts;
the representative-text cluster share is $0.886$ versus $0.685$.
The latter uses the same radius $0.30$ as \Cref{tab:allfeats}. A close pair alone
can reflect an isolated repetition, whereas cluster share measures the extent
of concentration across the group. Aligned-token entropy supplies a further
view of branching based on token identities rather than model probabilities.

\clearpage

\paragraph{Confidence also becomes more consistent across rollouts.}
\Cref{fig:gsm8k-features-r} measures the gap between the most confident and
median rollout and the dispersion of near-certain token rates. The
mean-likelihood max--median gap falls from $0.044$ to $0.012$
on seen prompts, versus $0.056$ to $0.033$ on unseen prompts.
The near-certain token-rate MAD ends at $0.009$ versus $0.021$.
Both signatures use variation across generations, rather than the absolute
confidence within a single rollout, motivating R as a separate axis.

\clearpage
\paragraph{Reliable answers complement similar solution paths.}
In \Cref{fig:gsm8k-features-a}, pass rate rises from $0.726$ to
$0.935$ on seen prompts, compared with $0.660$ to $0.724$
on unseen prompts. Solved at least once and Solved every time distinguish
occasional success from complete correctness at the fixed rollout budget.
Correct modal-answer share measures the mass converged on a correct answer,
while Modal-answer separation measures how far the most frequent answer leads
its runner-up. The final correct modal-answer share is $0.935$ versus
$0.706$. Different paths can reach the same answer, and a dominant answer
can be wrong; this motivates keeping both outcome and path-based signatures.

\clearpage

\section{Aggregation Details} \label{app:aggregation-details} This section provides the full construction underlying \Cref{sec:method-fusion,sec:method-weights,sec:method-refine}. \paragraph{Balanced axes.} The inner standardization in \Cref{eq:axismatrix} places signatures within an axis on a common scale, while the outer standardization places the resulting axes on a common scale before aggregation. Averaging within each axis first is important because the four axes contain different numbers of signatures; otherwise, an axis with more measurements would receive greater weight by construction.

\paragraph{Covariance-aware refinement.} Under a shared-covariance Gaussian model, Fisher's linear discriminant uses \begin{equation} w^\star=\Sigma^{-1}(\mu_1-\mu_0), \label{eq:fisher} \end{equation} which discounts redundant directions and exploits joint information across axes \citep{fisher1936discriminant}. Since membership labels are unavailable, we estimate the required quantities from the confident tails of $s^{(0)}$. Let $Q_\rho$ denote its empirical $\rho$-quantile and define $\mathcal{U}=\{q:s_q^{(0)}\le Q_\rho\}$ and $\mathcal{S}=\{q:s_q^{(0)}\ge Q_{1-\rho}\}$. We estimate \begin{align} \delta &= \bar{\mathbf{A}}_{\mathcal{S}} - \bar{\mathbf{A}}_{\mathcal{U}}, \label{eq:delta}\\ \widehat{\Sigma} &= \frac{1}{|\mathcal{U}|+|\mathcal{S}|-1} \sum_{\mathcal{C}\in\{\mathcal{U},\mathcal{S}\}} \sum_{q\in\mathcal{C}} \bigl(\mathbf{A}_{q\cdot}-\bar{\mathbf{A}}_{\mathcal{C}}\bigr) \bigl(\mathbf{A}_{q\cdot}-\bar{\mathbf{A}}_{\mathcal{C}}\bigr)^{\!\top}. \label{eq:sigma} \end{align} Here $\delta$ captures separation between the two tails, while $\widehat{\Sigma}$ captures within-group covariance. Because directly inverting $\widehat{\Sigma}$ can amplify estimation noise, we shrink it toward its diagonal following \citet{ledoit2004wellconditioned}, yielding the final refinement in \Cref{eq:refine}. We use $\lambda=0.1$ and $\varepsilon=10^{-6}$ and apply the refinement once.

\clearpage

% ===== B GRPO ===============================================================
\section{GRPO Training Hyperparameters}
\label{app:grpo}

\Cref{tab:hyper} summarizes the hyperparameters used for the four controlled
GRPO runs. All runs use full-parameter training with a learning rate of
$1\times10^{-5}$, zero KL and entropy coefficients, and one inner iteration.
Parameters not listed in the table use the corresponding TRL \citep{vonwerra2020trl} defaults.

\begin{table}[h]
\centering
\scriptsize
\setlength{\tabcolsep}{2.9pt}
\caption{GRPO hyperparameters for the four controlled runs. ``Effective batch''
is per-device batch $\times$ gradient accumulation $\times$ 8 GPUs. Training
temperature is also used for audit rollouts.}
\label{tab:hyper}
\fitwidth{%
\begin{tabular}{lcccc}
\toprule
& \shortstack{\mOLMo{}\\GSM8K}
& \shortstack{\mQwenMath{}\\AIME 2025}
& \shortstack{\mQwenMath{}\\AIME 2026}
& \shortstack{\mDeepSeekMath{}\\AIME 2025} \\
\midrule

Learning rate
& $1\times10^{-5}$
& $1\times10^{-5}$
& $1\times10^{-5}$
& $1\times10^{-5}$ \\

KL coefficient $\beta$
& $0$ & $0$ & $0$ & $0$ \\

Entropy coefficient
& $0$ & $0$ & $0$ & $0$ \\

Inner iterations
& $1$ & $1$ & $1$ & $1$ \\

Group size $G$
& 16 & 8 & 8 & 8 \\

Per-device batch
& 4 & 1 & 1 & 1 \\

Grad.\ accumulation
& 8 & 16 & 16 & 16 \\

Effective batch
& 256 & 128 & 128 & 128 \\

Max completion tokens
& 2048 & 4096 & 4096 & 3072 \\

Training temperature
& 0.6 & 1.0 & 1.0 & 1.0 \\

\bottomrule
\end{tabular}}
\end{table}

% ===== C DATA ===============================================================
\section{Dataset Construction}
\label{app:data}

\paragraph{\pOLMoGSM{}.}
For training, we use the GSM8K training split \citep{cobbe2021gsm8k}. Since
OLMo is trained through an open pipeline, we can verify that its pretraining and
instruction-tuning data do not include the GSM8K test split. For the membership
audit, we sample 200 seen questions from the training split and 200 unseen
questions from the official test split.

\paragraph{\pQwenAimeFive{}, \pQwenAimeSix{}, and \pDSAime{}.}
For each AIME experiment, we split the 30 competition problems evenly into training and held-out sets. AIME 2025 is used for \pQwenAimeFive{} and \pDSAime{}, while \pQwenAimeSix{} uses AIME 2026. Because 15 competition problems are too few for RL training, we augment the training split with 30\,000 NuminaMath \citep{numina2024math} problems. For AIME 2025, we additionally exclude two competition problems that have highly similar counterparts in NuminaMath, to reduce the risk of pre-existing overlap and ensure a cleaner evaluation of RL-stage contamination.

\paragraph{Public checkpoints.}
For \pJustRL{}, \pDAPO{}, \pSimpleRL{}, and \pORZ{}, we can't control the
training process. We therefore derive membership labels from the released RL
prompt sets like \citet{zhang2026minknn}. Each audit pool contains 300 RL-training members and 300 non-members per public model. The non-member pool consists of 100 BeyondAIME, 100 Omni-Math, 40 MATH-500, 30 AIME 2024, and 30 AIME 2025 questions and we checked for exact duplicates between member and non-member pools and found none..

\clearpage
% ===== E OTHER ABLATION AND ROBUSTNESS =======================================

\section{Prompt-rewriting procedure}
\label{app:paraphrase-prompts}

We use Gemini 3.5 Flash \citep{google2026gemini35flash} to construct controlled
variants of GSM8K prompts at increasing levels of semantic-preserving
transformation. For all paraphrase conditions, the model is instructed to
preserve the mathematical problem exactly: every numerical value must remain
unchanged, named entities and objects must be preserved, the question being
asked must remain the same, and the correct answer must not change. The model
is further instructed not to add or remove information, solve the problem, or
provide any explanation beyond the rewritten prompt.

For \emph{light} paraphrasing, we ask the model to make primarily lexical
substitutions, replacing a limited fraction of content words with synonyms
while preserving sentence order, clause structure, and grammatical voice. For
\emph{medium} paraphrasing, we additionally permit clauses to be reordered
within sentences and allow changes between active and passive voice, while
keeping the same number of sentences. For \emph{heavy} paraphrasing, we ask for
a substantially different verbal realization of the same problem: sentences
may be merged or split, the passage may be reorganized, and the register may be
changed, while all numerical values, entities, mathematical relations, and the
answer remain fixed. The one- and two-word conditions are more conservative
versions in which only a minimal number of lexical changes are introduced.

We also construct \emph{cover-story} rewrites designed to remove the original
surface scenario while preserving its underlying computation. To do so, we
first ask the model to extract the problem into a structured representation
containing its numerical parameters, their semantic roles, the relevant
entities, and an executable computation that reproduces the original answer
from those parameters alone. We then provide this representation to a second
rewrite step and ask the model to instantiate the same computation in an
entirely different domain, with new people, objects, activities, and narrative
context. In the \emph{fixed-number} condition, all original numerical values
are retained and assigned the same computational roles in the new story. In the
\emph{resampled-number} condition, the original values are replaced by a new
set of values while the computational structure is kept unchanged; the model
is explicitly instructed not to reuse the original numbers and to ensure that
the new quantities remain plausible for the rewritten setting.

For every transformation condition, we sample three independent rewrites to
introduce variation in the surface realization. Outputs that fail to preserve
the intended mathematical semantics or otherwise violate the transformation
constraints are excluded from evaluation. 

\clearpage

\section{The Aggregate Membership Signal Emerges After RL}
\label{app:base-control}

To examine whether the membership signatures are already present before RL,
we repeat the audit on the matched base policy $\pi_{\theta_0}$ for each
controlled run, keeping the candidate pool, membership labels, rollout
budget, and sampling settings unchanged. We evaluate both the individual
axes and their aggregation through \scarcal{}.

As shown in \Cref{tab:base}, \scarcal{} performs near chance on all four
base policies, whereas membership separation becomes substantially stronger
after RL. Some individual axes already exhibit separation before training,
particularly on the small AIME pools. Thus, while RL does not necessarily
introduce every signature from scratch, these controls show that the
aggregate membership signature captured by \scarcal{} is largely absent
before RL and becomes considerably more informative after training.

\begin{table}[h]
\centering
\small
\caption{Base-policy control. ROC-AUC on $\pi_{\theta_0}$, with the audited
\scarcal{} score shown for reference.}
\label{tab:base}
\begin{tabular}{lcccccc}
\toprule
& \multicolumn{5}{c}{Base policy} & \multicolumn{1}{c}{Audited} \\
\cmidrule(lr){2-6}\cmidrule(lr){7-7}
Pipeline
& \multicolumn{1}{c}{S}
& \multicolumn{1}{c}{C}
& \multicolumn{1}{c}{A}
& \multicolumn{1}{c}{R}
& \multicolumn{1}{c}{\scarcal{}}
& \multicolumn{1}{c}{\scarcal{}} \\
\midrule
OLMo / GSM8K
& .524\dd{\pm.029}
& .546\dd{\pm.029}
& .547\dd{\pm.029}
& .528\dd{\pm.029}
& .553\dd{\pm.029}
& .691 \\

Qwen / AIME25
& .395\dd{\pm.111}
& .610\dd{\pm.113}
& .592\dd{\pm.109}
& .559\dd{\pm.118}
& .523\dd{\pm.118}
& .687 \\

Qwen / AIME26
& .462\dd{\pm.111}
& .658\dd{\pm.104}
& .609\dd{\pm.102}
& .547\dd{\pm.110}
& .533\dd{\pm.111}
& .787 \\

DS-Math / AIME25
& .487\dd{\pm.115}
& .446\dd{\pm.116}
& .362\dd{\pm.088}
& .482\dd{\pm.115}
& .492\dd{\pm.116}
& .851 \\
\bottomrule
\end{tabular}
\end{table}

\subsection{Component ablations}
\label{sec:analysis-fusion}

\Cref{tab:abl} isolates the contribution of the two aggregation components in \scarcal{}: label-free reliability weighting and covariance-aware refinement. Removing either component reduces overall performance, and removing both causes a further drop. Importantly, even the simplest variant without weighting or refinement still outperforms the strongest baseline, showing that much of the gain already comes from combining the four complementary RL axes. The additional weighting and refinement steps then provide further improvements, with the full \scarcal{} achieving the strongest overall performance.

\begin{table}[h]
\centering
\footnotesize
\setlength{\tabcolsep}{1.8pt}
\caption{Component ablations of \scarcal{}. The baseline with the highest mean AUC (Min-kNN) is
shown for reference.}
\label{tab:abl}
\scriptsize
\fitwidth{%
\begin{tabular}{l cccccccc c}
\toprule
Variant & \sJustRL & \sDAPO & \sSimpleRL & \sORZ & \sOLMo & \sQwenFive & \sQwenSix & \sDSAime & Mean \\
\midrule
\scarcal{} (full)
 & .711 & .809 & .743 & .830 & .691 & .687 & .787 & .851 & \best{.764} \\
\midrule
SCAR-Agreement$\times$Bimodality ($-$ refinement)
 & .714 & .805 & .747 & .822 & .681 & .672 & .720 & .769 & .741 \\
SCAR-Uniform+Refine ($-$ weights)
 & .714 & .805 & .748 & .830 & .691 & .672 & .791 & .682 & .742 \\
SCAR-Uniform ($-$ both)
 & .713 & .793 & .748 & .815 & .681 & .656 & .751 & .738 & .737 \\
\midrule
Best baseline (Min-kNN)
 & .633 & .738 & .741 & .817 & .637 & .574 & .724 & .523 & .673 \\
\bottomrule
\end{tabular}}
\end{table}

\clearpage

\section{Other ablations}
\label{app:other-ablation}

\subsection{Hyperparameter Sensitivity}
\label{sec:hyperparam_sensitivity}

\scarcal{} uses the same aggregation hyperparameters,
$(\rho,\lambda)=(0.30,0.10)$, across all pipelines, where $\rho$
controls the pseudo-labeled tail fraction and $\lambda$ controls
covariance shrinkage. To assess sensitivity to these choices, we
evaluate a grid of hyperparameter configurations while keeping
all 15 signatures fixed.

\begin{table}[h]
\centering
\caption{Mean ROC-AUC across eight pipelines for different
hyperparameter configurations. The default configuration is
$(\rho,\lambda)=(0.30,0.10)$.}
\label{tab:hyperparam_sensitivity}
\small
\begin{tabular}{lccccc}
\toprule
& \multicolumn{5}{c}{$\lambda$} \\
\cmidrule(lr){2-6}
$\rho$ & 0.05 & 0.10 & 0.25 & 0.50 & 1.00 \\
\midrule
0.10 & .7196 & .7240 & .7251 & .7286 & .7395 \\
0.20 & .7375 & .7374 & .7422 & .7412 & .7368 \\
0.30 & \textbf{.7644} & .7636 & .7620 & .7591 & .7519 \\
0.40 & .7491 & .7490 & .7488 & .7492 & .7456 \\
\bottomrule
\end{tabular}
\end{table}

The default configuration achieves a mean ROC-AUC of $0.7636$,
close to the best evaluated configuration ($0.7644$).
Performance also remains relatively stable across different
covariance-shrinkage values near the default tail fraction.
These results indicate that \scarcal{} does not require precise
hyperparameter tuning to achieve strong performance.

\clearpage

\subsection{Robustness to Aggregation Rules and Signature Selection}
\label{sec:aggregation-study}

Having established hat an ensemble of multiple signatures achieves the best membership inference performance, we next analyze how
much performance depends on the particular rule used to combine them, as well as how many such signatures are needed for membership inference. 

\begin{figure}[h!]
\centering

\begin{subfigure}[b]{0.50\textwidth}
    \centering
    \includegraphics[width=\textwidth]{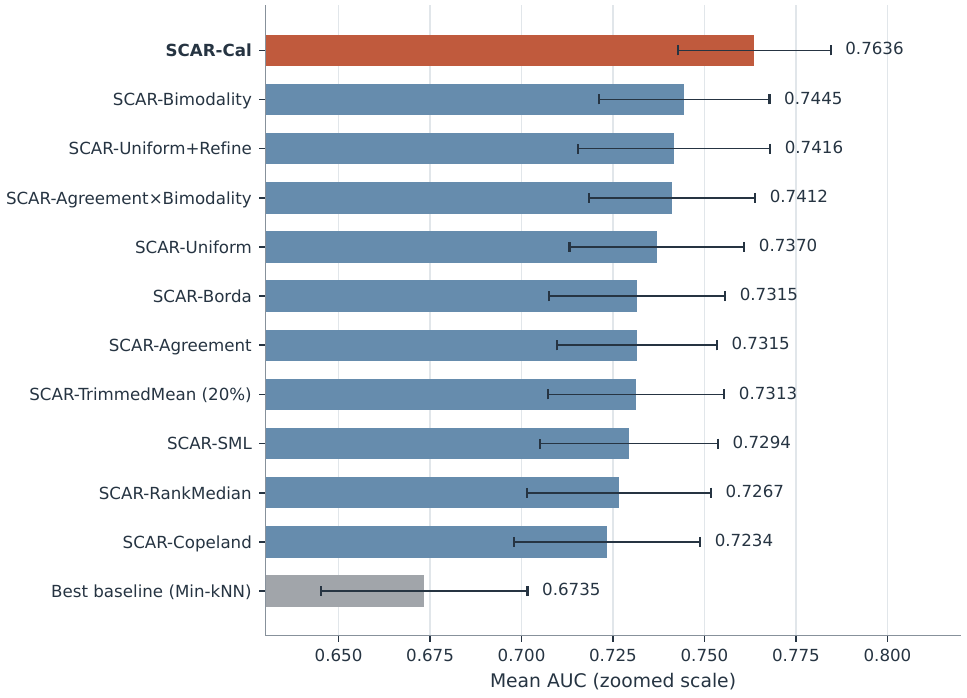}
    \caption{Comparison of eleven unsupervised aggregation strategies over the same four axes.}
    \label{fig:agg}
\end{subfigure}
\hfill
\begin{subfigure}[b]{0.48\textwidth}
    \centering
    \includegraphics[width=\textwidth]{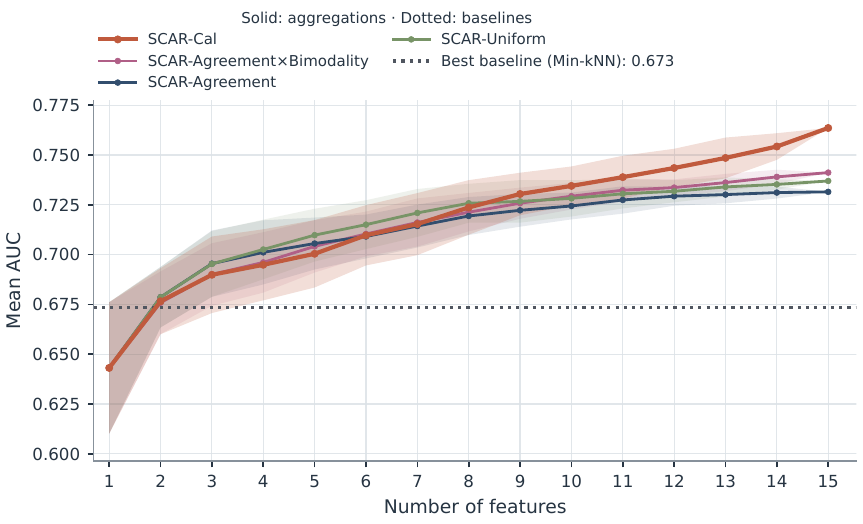}
    \caption{Mean ROC-AUC across eight benchmarks as signatures are added in 30 random orders; shading shows $\pm 1$ standard deviation.}
    \label{fig:accretion}
\end{subfigure}

\caption{\textbf{Robustness of multi-signature aggregation}. \textbf{Left}: performance across different aggregation rules. \textbf{Right}: performance as the number of signatures increases. Per-pipeline results are reported in Appendix~\ref{app:aggregation-numbers}.}
\label{fig:aggregation-analysis}
\end{figure}

We first compare \scarcal{} with ten additional unsupervised aggregation rules
applied to the same four axes, spanning uniform averaging, rank-based fusion,
separation-driven weighting, and spectral weighting \citep{parisi2014spectral} (\Cref{fig:agg}). Our results show that all eleven aggregation strategies exceed both the strongest individual axis and the strongest individual baseline in macro-average ROC-AUC across the eight pipelines, suggesting that the main contribution of SCAR comes from
representing RL exposure along multiple complementary axes, and that this
benefit is relatively robust to the specific aggregation rule used. In particular, SCAR-Uniform reaches .737 mean AUC without reliability weighting or covariance refinement, compared with .673 for Min-kNN, the best baseline (\scarcal{} increases this further to .764).

To test SCAR's robustness to the choice of signatures, we also evaluate \scarcal{} over 30 random signature addition orders (\Cref{fig:accretion}). We observe that performance improves steadily as signatures are added. With only three randomly selected signatures, average performance already exceeds the strongest baseline, highlighting the benefit of combining complementary signals. Notably, \scarcal{} begins to outperform simpler aggregation methods more substantially around nine signatures. As more signatures become available, its adaptive weighting can better identify informative axes, while covariance-aware refinement accounts for redundancy between them, providing an advantage over uniform averaging.

\clearpage

\clearpage

\subsection{Impact of the Rollout Budget (\texorpdfstring{$N$}{N})}
\label{app:analysis-rollouts}

The primary operational parameter under the auditor's control is the number of sampled rollouts, $N$. \Cref{tab:budget} evaluates detection performance as $N$ scales from $1$ to $16$. \scarcal{} improves overall from $0.6739$ at $N{=}1$ to $0.7636$ at $N{=}16$, consistently outperforming the best baseline at every budget. The scaling trend directly supports our core formulation. At $N=1$, signatures requiring comparisons across multiple rollouts,
particularly those in the Collapse (C) and Rollout-sharpening (R)
axes, are undefined or constant. The remaining informative signatures
belong to the Self-sharpening (S) and Answer saturation (A) axes. The most substantial performance jump occurs between $N{=}8$ and $N{=}16$, as additional samples stabilize estimates of trajectory agreement and inter-rollout dispersion. This underscores that multi-rollout signatures provide crucial signal that single-sample detectors fundamentally cannot capture.

\begin{table}[h]
\centering
\small
\setlength{\tabcolsep}{10pt}
\caption{Mean ROC-AUC across pipelines as a function of the rollout budget $N$.
\scarcal{} carries $\pm 1$ bootstrap standard deviation over $600$ paired resamples of
the audited questions. The best-baseline column is a post-hoc maximum over a
candidate set rather than a single estimator, so no interval is quoted for it.}
\label{tab:budget}
\begin{tabular}{rcc}
\toprule
$N$ & \scarcal{} & Best Baseline \\
\midrule
1 & 0.6739\dd{\pm.025} & 0.6574 \\
2 & 0.6952\dd{\pm.028} & 0.6574 \\
4 & 0.6902\dd{\pm.027} & 0.6574 \\
8 & 0.7225\dd{\pm.026} & 0.6631 \\
16 & \textbf{0.7636}\dd{\pm.021} & 0.6735 \\
\bottomrule
\end{tabular}
\end{table}

\clearpage

% ===== PER-PIPELINE AGGREGATION NUMBERS ======================================
\subsection{Per-Pipeline Aggregation and Signature-Addition Results}
\label{app:aggregation-numbers}

\Cref{tab:aggregation-per-pipeline} gives the values underlying the aggregation
comparison in \Cref{fig:agg}, separately for every model--dataset pipeline.
\Cref{tab:feature-addition-scar,tab:feature-addition-seed,tab:feature-addition-agreement,tab:feature-addition-uniform}
give the per-pipeline values for every signature count in \Cref{fig:accretion}.
All results use the same fixed signature definitions and aggregation parameters
as those figures. Bootstrap uncertainty for aggregation rules and variation
across random signature orders are reported separately in the table captions.

\begin{table}[h]
\centering
\small
\setlength{\tabcolsep}{2.2pt}
\renewcommand{\arraystretch}{1.35}
\caption{Per-pipeline ROC-AUC for the aggregation rules in \Cref{fig:agg}. Each cell shows the full-pool estimate above its $\pm1$ bootstrap SD (4,000 paired question resamples). Bold marks the largest estimate in each column. The mean and its SD use the same eight-pipeline averaging as the plot; Min-kNN is the fixed baseline shown there.}
\label{tab:aggregation-per-pipeline}
\fitwidth{%
\begin{tabular}{lccccccccc}
\toprule
Aggregation & \sJustRL{} & \sDAPO{} & \sSimpleRL{} & \sORZ{} & \shortstack{OLMo\\GSM8K} & \shortstack{Qwen\\AIME25} & \shortstack{Qwen\\AIME26} & \shortstack{DS-Math\\AIME25} & Mean \\
\midrule
\scarcal{} & \shortstack[c]{.7107\\{\scriptsize$\pm.021$}} & \shortstack[c]{\textbf{.8094}\\{\scriptsize$\pm.018$}} & \shortstack[c]{.7429\\{\scriptsize$\pm.020$}} & \shortstack[c]{.8296\\{\scriptsize$\pm.017$}} & \shortstack[c]{.6911\\{\scriptsize$\pm.027$}} & \shortstack[c]{\textbf{.6872}\\{\scriptsize$\pm.106$}} & \shortstack[c]{.7867\\{\scriptsize$\pm.087$}} & \shortstack[c]{\textbf{.8513}\\{\scriptsize$\pm.075$}} & \shortstack[c]{\textbf{.7636}\\{\scriptsize$\pm.021$}} \\
SCAR-Bimodality & \shortstack[c]{.7136\\{\scriptsize$\pm.021$}} & \shortstack[c]{.8069\\{\scriptsize$\pm.018$}} & \shortstack[c]{.7475\\{\scriptsize$\pm.020$}} & \shortstack[c]{.8242\\{\scriptsize$\pm.017$}} & \shortstack[c]{.6803\\{\scriptsize$\pm.027$}} & \shortstack[c]{.6564\\{\scriptsize$\pm.111$}} & \shortstack[c]{.7422\\{\scriptsize$\pm.092$}} & \shortstack[c]{.7846\\{\scriptsize$\pm.088$}} & \shortstack[c]{.7445\\{\scriptsize$\pm.023$}} \\
SCAR-Uniform+Refine & \shortstack[c]{.7144\\{\scriptsize$\pm.021$}} & \shortstack[c]{.8048\\{\scriptsize$\pm.018$}} & \shortstack[c]{.7478\\{\scriptsize$\pm.020$}} & \shortstack[c]{\textbf{.8301}\\{\scriptsize$\pm.017$}} & \shortstack[c]{\textbf{.6911}\\{\scriptsize$\pm.027$}} & \shortstack[c]{.6718\\{\scriptsize$\pm.110$}} & \shortstack[c]{\textbf{.7911}\\{\scriptsize$\pm.086$}} & \shortstack[c]{.6821\\{\scriptsize$\pm.105$}} & \shortstack[c]{.7416\\{\scriptsize$\pm.026$}} \\
SCAR-Agreement$\times$Bimodality & \shortstack[c]{.7137\\{\scriptsize$\pm.021$}} & \shortstack[c]{.8053\\{\scriptsize$\pm.018$}} & \shortstack[c]{.7469\\{\scriptsize$\pm.020$}} & \shortstack[c]{.8216\\{\scriptsize$\pm.018$}} & \shortstack[c]{.6811\\{\scriptsize$\pm.027$}} & \shortstack[c]{.6718\\{\scriptsize$\pm.109$}} & \shortstack[c]{.7200\\{\scriptsize$\pm.096$}} & \shortstack[c]{.7692\\{\scriptsize$\pm.092$}} & \shortstack[c]{.7412\\{\scriptsize$\pm.023$}} \\
SCAR-Uniform & \shortstack[c]{.7128\\{\scriptsize$\pm.021$}} & \shortstack[c]{.7934\\{\scriptsize$\pm.018$}} & \shortstack[c]{\textbf{.7480}\\{\scriptsize$\pm.020$}} & \shortstack[c]{.8150\\{\scriptsize$\pm.018$}} & \shortstack[c]{.6807\\{\scriptsize$\pm.027$}} & \shortstack[c]{.6564\\{\scriptsize$\pm.110$}} & \shortstack[c]{.7511\\{\scriptsize$\pm.090$}} & \shortstack[c]{.7385\\{\scriptsize$\pm.097$}} & \shortstack[c]{.7370\\{\scriptsize$\pm.024$}} \\
SCAR-Borda & \shortstack[c]{.7193\\{\scriptsize$\pm.021$}} & \shortstack[c]{.7971\\{\scriptsize$\pm.018$}} & \shortstack[c]{.7293\\{\scriptsize$\pm.021$}} & \shortstack[c]{.8165\\{\scriptsize$\pm.018$}} & \shortstack[c]{.6615\\{\scriptsize$\pm.028$}} & \shortstack[c]{.6564\\{\scriptsize$\pm.113$}} & \shortstack[c]{.7800\\{\scriptsize$\pm.088$}} & \shortstack[c]{.6923\\{\scriptsize$\pm.104$}} & \shortstack[c]{.7315\\{\scriptsize$\pm.024$}} \\
SCAR-Agreement & \shortstack[c]{.7155\\{\scriptsize$\pm.021$}} & \shortstack[c]{.7910\\{\scriptsize$\pm.018$}} & \shortstack[c]{.7464\\{\scriptsize$\pm.020$}} & \shortstack[c]{.8119\\{\scriptsize$\pm.018$}} & \shortstack[c]{.6804\\{\scriptsize$\pm.027$}} & \shortstack[c]{.6513\\{\scriptsize$\pm.111$}} & \shortstack[c]{.7378\\{\scriptsize$\pm.093$}} & \shortstack[c]{.7179\\{\scriptsize$\pm.098$}} & \shortstack[c]{.7315\\{\scriptsize$\pm.022$}} \\
SCAR-TrimmedMean (20\%) & \shortstack[c]{.7192\\{\scriptsize$\pm.021$}} & \shortstack[c]{.7971\\{\scriptsize$\pm.018$}} & \shortstack[c]{.7293\\{\scriptsize$\pm.021$}} & \shortstack[c]{.8165\\{\scriptsize$\pm.018$}} & \shortstack[c]{.6615\\{\scriptsize$\pm.028$}} & \shortstack[c]{.6564\\{\scriptsize$\pm.113$}} & \shortstack[c]{.7778\\{\scriptsize$\pm.088$}} & \shortstack[c]{.6923\\{\scriptsize$\pm.104$}} & \shortstack[c]{.7313\\{\scriptsize$\pm.024$}} \\
SCAR-SML & \shortstack[c]{.7156\\{\scriptsize$\pm.021$}} & \shortstack[c]{.7923\\{\scriptsize$\pm.018$}} & \shortstack[c]{.7475\\{\scriptsize$\pm.020$}} & \shortstack[c]{.8139\\{\scriptsize$\pm.018$}} & \shortstack[c]{.6804\\{\scriptsize$\pm.027$}} & \shortstack[c]{.6564\\{\scriptsize$\pm.110$}} & \shortstack[c]{.7467\\{\scriptsize$\pm.091$}} & \shortstack[c]{.6821\\{\scriptsize$\pm.104$}} & \shortstack[c]{.7294\\{\scriptsize$\pm.024$}} \\
SCAR-RankMedian & \shortstack[c]{\textbf{.7220}\\{\scriptsize$\pm.021$}} & \shortstack[c]{.7848\\{\scriptsize$\pm.019$}} & \shortstack[c]{.7226\\{\scriptsize$\pm.021$}} & \shortstack[c]{.8117\\{\scriptsize$\pm.018$}} & \shortstack[c]{.6535\\{\scriptsize$\pm.028$}} & \shortstack[c]{.6564\\{\scriptsize$\pm.109$}} & \shortstack[c]{.7600\\{\scriptsize$\pm.092$}} & \shortstack[c]{.7026\\{\scriptsize$\pm.103$}} & \shortstack[c]{.7267\\{\scriptsize$\pm.025$}} \\
SCAR-Copeland & \shortstack[c]{.7052\\{\scriptsize$\pm.021$}} & \shortstack[c]{.7915\\{\scriptsize$\pm.018$}} & \shortstack[c]{.7264\\{\scriptsize$\pm.021$}} & \shortstack[c]{.8120\\{\scriptsize$\pm.018$}} & \shortstack[c]{.6568\\{\scriptsize$\pm.028$}} & \shortstack[c]{.6538\\{\scriptsize$\pm.108$}} & \shortstack[c]{.7622\\{\scriptsize$\pm.091$}} & \shortstack[c]{.6795\\{\scriptsize$\pm.103$}} & \shortstack[c]{.7234\\{\scriptsize$\pm.025$}} \\
\midrule
Best baseline (Min-kNN) & \shortstack[c]{.6333\\{\scriptsize$\pm.023$}} & \shortstack[c]{.7383\\{\scriptsize$\pm.020$}} & \shortstack[c]{.7405\\{\scriptsize$\pm.020$}} & \shortstack[c]{.8166\\{\scriptsize$\pm.018$}} & \shortstack[c]{.6371\\{\scriptsize$\pm.028$}} & \shortstack[c]{.5744\\{\scriptsize$\pm.115$}} & \shortstack[c]{.7244\\{\scriptsize$\pm.094$}} & \shortstack[c]{.5231\\{\scriptsize$\pm.118$}} & \shortstack[c]{.6735\\{\scriptsize$\pm.028$}} \\
\bottomrule
\end{tabular}}
\end{table}

\clearpage
\begin{table}[h]
\centering
\small
\setlength{\tabcolsep}{2.2pt}
\renewcommand{\arraystretch}{1.35}
\caption{\scarcal{}: per-pipeline feature-addition values underlying \Cref{fig:accretion}. Each cell shows mean AUC above its $\pm1$ SD across 30 random feature orders. This SD measures feature-order variation, not bootstrap uncertainty. The final column gives the plotted mean across eight pipelines and its across-order SD. The constant Min-kNN reference is given in \Cref{tab:aggregation-per-pipeline}.}
\label{tab:feature-addition-scar}
\fitwidth{%
\begin{tabular}{lccccccccc}
\toprule
Features & \sJustRL{} & \sDAPO{} & \sSimpleRL{} & \sORZ{} & \shortstack{OLMo\\GSM8K} & \shortstack{Qwen\\AIME25} & \shortstack{Qwen\\AIME26} & \shortstack{DS-Math\\AIME25} & Mean \\
\midrule
1 & \shortstack[c]{.6050\\{\scriptsize$\pm.083$}} & \shortstack[c]{.6896\\{\scriptsize$\pm.081$}} & \shortstack[c]{.6625\\{\scriptsize$\pm.052$}} & \shortstack[c]{.7207\\{\scriptsize$\pm.056$}} & \shortstack[c]{.6226\\{\scriptsize$\pm.038$}} & \shortstack[c]{.6048\\{\scriptsize$\pm.066$}} & \shortstack[c]{.6511\\{\scriptsize$\pm.073$}} & \shortstack[c]{.5887\\{\scriptsize$\pm.098$}} & \shortstack[c]{.6431\\{\scriptsize$\pm.032$}} \\
2 & \shortstack[c]{.6614\\{\scriptsize$\pm.056$}} & \shortstack[c]{.7465\\{\scriptsize$\pm.028$}} & \shortstack[c]{.6983\\{\scriptsize$\pm.040$}} & \shortstack[c]{.7629\\{\scriptsize$\pm.042$}} & \shortstack[c]{.6468\\{\scriptsize$\pm.026$}} & \shortstack[c]{.6041\\{\scriptsize$\pm.067$}} & \shortstack[c]{.6696\\{\scriptsize$\pm.060$}} & \shortstack[c]{.6232\\{\scriptsize$\pm.087$}} & \shortstack[c]{.6766\\{\scriptsize$\pm.016$}} \\
3 & \shortstack[c]{.6775\\{\scriptsize$\pm.038$}} & \shortstack[c]{.7626\\{\scriptsize$\pm.025$}} & \shortstack[c]{.7218\\{\scriptsize$\pm.022$}} & \shortstack[c]{.7907\\{\scriptsize$\pm.035$}} & \shortstack[c]{.6535\\{\scriptsize$\pm.022$}} & \shortstack[c]{.6058\\{\scriptsize$\pm.058$}} & \shortstack[c]{.6786\\{\scriptsize$\pm.064$}} & \shortstack[c]{.6286\\{\scriptsize$\pm.093$}} & \shortstack[c]{.6899\\{\scriptsize$\pm.019$}} \\
4 & \shortstack[c]{.6868\\{\scriptsize$\pm.018$}} & \shortstack[c]{.7729\\{\scriptsize$\pm.023$}} & \shortstack[c]{.7213\\{\scriptsize$\pm.020$}} & \shortstack[c]{.7983\\{\scriptsize$\pm.025$}} & \shortstack[c]{.6605\\{\scriptsize$\pm.018$}} & \shortstack[c]{.5956\\{\scriptsize$\pm.052$}} & \shortstack[c]{.6855\\{\scriptsize$\pm.063$}} & \shortstack[c]{.6383\\{\scriptsize$\pm.094$}} & \shortstack[c]{.6949\\{\scriptsize$\pm.018$}} \\
5 & \shortstack[c]{.6896\\{\scriptsize$\pm.015$}} & \shortstack[c]{.7773\\{\scriptsize$\pm.020$}} & \shortstack[c]{.7268\\{\scriptsize$\pm.019$}} & \shortstack[c]{.8053\\{\scriptsize$\pm.026$}} & \shortstack[c]{.6643\\{\scriptsize$\pm.018$}} & \shortstack[c]{.6115\\{\scriptsize$\pm.045$}} & \shortstack[c]{.6984\\{\scriptsize$\pm.067$}} & \shortstack[c]{.6303\\{\scriptsize$\pm.105$}} & \shortstack[c]{.7004\\{\scriptsize$\pm.017$}} \\
6 & \shortstack[c]{.6955\\{\scriptsize$\pm.009$}} & \shortstack[c]{.7824\\{\scriptsize$\pm.017$}} & \shortstack[c]{.7273\\{\scriptsize$\pm.019$}} & \shortstack[c]{.8060\\{\scriptsize$\pm.030$}} & \shortstack[c]{.6694\\{\scriptsize$\pm.017$}} & \shortstack[c]{.6251\\{\scriptsize$\pm.040$}} & \shortstack[c]{.7181\\{\scriptsize$\pm.053$}} & \shortstack[c]{.6537\\{\scriptsize$\pm.091$}} & \shortstack[c]{.7097\\{\scriptsize$\pm.015$}} \\
7 & \shortstack[c]{.6969\\{\scriptsize$\pm.008$}} & \shortstack[c]{.7854\\{\scriptsize$\pm.016$}} & \shortstack[c]{.7304\\{\scriptsize$\pm.015$}} & \shortstack[c]{.8098\\{\scriptsize$\pm.024$}} & \shortstack[c]{.6732\\{\scriptsize$\pm.020$}} & \shortstack[c]{.6373\\{\scriptsize$\pm.037$}} & \shortstack[c]{.7293\\{\scriptsize$\pm.041$}} & \shortstack[c]{.6603\\{\scriptsize$\pm.102$}} & \shortstack[c]{.7153\\{\scriptsize$\pm.015$}} \\
8 & \shortstack[c]{.7003\\{\scriptsize$\pm.006$}} & \shortstack[c]{.7909\\{\scriptsize$\pm.015$}} & \shortstack[c]{.7350\\{\scriptsize$\pm.015$}} & \shortstack[c]{.8153\\{\scriptsize$\pm.021$}} & \shortstack[c]{.6787\\{\scriptsize$\pm.017$}} & \shortstack[c]{.6426\\{\scriptsize$\pm.036$}} & \shortstack[c]{.7455\\{\scriptsize$\pm.031$}} & \shortstack[c]{.6814\\{\scriptsize$\pm.087$}} & \shortstack[c]{.7237\\{\scriptsize$\pm.013$}} \\
9 & \shortstack[c]{.7020\\{\scriptsize$\pm.006$}} & \shortstack[c]{.7927\\{\scriptsize$\pm.015$}} & \shortstack[c]{.7368\\{\scriptsize$\pm.014$}} & \shortstack[c]{.8156\\{\scriptsize$\pm.020$}} & \shortstack[c]{.6839\\{\scriptsize$\pm.009$}} & \shortstack[c]{.6528\\{\scriptsize$\pm.033$}} & \shortstack[c]{.7523\\{\scriptsize$\pm.028$}} & \shortstack[c]{.7075\\{\scriptsize$\pm.069$}} & \shortstack[c]{.7305\\{\scriptsize$\pm.010$}} \\
10 & \shortstack[c]{.7032\\{\scriptsize$\pm.005$}} & \shortstack[c]{.7958\\{\scriptsize$\pm.013$}} & \shortstack[c]{.7394\\{\scriptsize$\pm.011$}} & \shortstack[c]{.8186\\{\scriptsize$\pm.015$}} & \shortstack[c]{.6849\\{\scriptsize$\pm.009$}} & \shortstack[c]{.6526\\{\scriptsize$\pm.033$}} & \shortstack[c]{.7535\\{\scriptsize$\pm.026$}} & \shortstack[c]{.7282\\{\scriptsize$\pm.067$}} & \shortstack[c]{.7345\\{\scriptsize$\pm.010$}} \\
11 & \shortstack[c]{.7041\\{\scriptsize$\pm.004$}} & \shortstack[c]{.7991\\{\scriptsize$\pm.012$}} & \shortstack[c]{.7421\\{\scriptsize$\pm.009$}} & \shortstack[c]{.8241\\{\scriptsize$\pm.010$}} & \shortstack[c]{.6860\\{\scriptsize$\pm.007$}} & \shortstack[c]{.6511\\{\scriptsize$\pm.031$}} & \shortstack[c]{.7567\\{\scriptsize$\pm.022$}} & \shortstack[c]{.7480\\{\scriptsize$\pm.070$}} & \shortstack[c]{.7389\\{\scriptsize$\pm.011$}} \\
12 & \shortstack[c]{.7062\\{\scriptsize$\pm.004$}} & \shortstack[c]{.8015\\{\scriptsize$\pm.009$}} & \shortstack[c]{.7428\\{\scriptsize$\pm.009$}} & \shortstack[c]{.8264\\{\scriptsize$\pm.007$}} & \shortstack[c]{.6865\\{\scriptsize$\pm.006$}} & \shortstack[c]{.6591\\{\scriptsize$\pm.029$}} & \shortstack[c]{.7661\\{\scriptsize$\pm.019$}} & \shortstack[c]{.7595\\{\scriptsize$\pm.073$}} & \shortstack[c]{.7435\\{\scriptsize$\pm.009$}} \\
13 & \shortstack[c]{.7081\\{\scriptsize$\pm.003$}} & \shortstack[c]{.8033\\{\scriptsize$\pm.007$}} & \shortstack[c]{.7434\\{\scriptsize$\pm.008$}} & \shortstack[c]{.8272\\{\scriptsize$\pm.006$}} & \shortstack[c]{.6880\\{\scriptsize$\pm.003$}} & \shortstack[c]{.6663\\{\scriptsize$\pm.027$}} & \shortstack[c]{.7754\\{\scriptsize$\pm.016$}} & \shortstack[c]{.7768\\{\scriptsize$\pm.069$}} & \shortstack[c]{.7486\\{\scriptsize$\pm.010$}} \\
14 & \shortstack[c]{.7090\\{\scriptsize$\pm.003$}} & \shortstack[c]{.8073\\{\scriptsize$\pm.005$}} & \shortstack[c]{.7430\\{\scriptsize$\pm.005$}} & \shortstack[c]{.8283\\{\scriptsize$\pm.004$}} & \shortstack[c]{.6897\\{\scriptsize$\pm.003$}} & \shortstack[c]{.6682\\{\scriptsize$\pm.022$}} & \shortstack[c]{.7759\\{\scriptsize$\pm.013$}} & \shortstack[c]{.8130\\{\scriptsize$\pm.054$}} & \shortstack[c]{.7543\\{\scriptsize$\pm.007$}} \\
15 & \shortstack[c]{.7107\\{\scriptsize$\pm.000$}} & \shortstack[c]{.8094\\{\scriptsize$\pm.000$}} & \shortstack[c]{.7429\\{\scriptsize$\pm.000$}} & \shortstack[c]{.8296\\{\scriptsize$\pm.000$}} & \shortstack[c]{.6911\\{\scriptsize$\pm.000$}} & \shortstack[c]{.6872\\{\scriptsize$\pm.000$}} & \shortstack[c]{.7867\\{\scriptsize$\pm.000$}} & \shortstack[c]{.8513\\{\scriptsize$\pm.000$}} & \shortstack[c]{.7636\\{\scriptsize$\pm.000$}} \\
\bottomrule
\end{tabular}}
\end{table}

\clearpage
\begin{table}[h]
\centering
\small
\setlength{\tabcolsep}{2.2pt}
\renewcommand{\arraystretch}{1.35}
\caption{SCAR-Agreement$\times$Bimodality: per-pipeline feature-addition values underlying \Cref{fig:accretion}. Each cell shows mean AUC above its $\pm1$ SD across 30 random feature orders. This SD measures feature-order variation, not bootstrap uncertainty. The final column gives the plotted mean across eight pipelines and its across-order SD. The constant Min-kNN reference is given in \Cref{tab:aggregation-per-pipeline}.}
\label{tab:feature-addition-seed}
\fitwidth{%
\begin{tabular}{lccccccccc}
\toprule
Features & \sJustRL{} & \sDAPO{} & \sSimpleRL{} & \sORZ{} & \shortstack{OLMo\\GSM8K} & \shortstack{Qwen\\AIME25} & \shortstack{Qwen\\AIME26} & \shortstack{DS-Math\\AIME25} & Mean \\
\midrule
1 & \shortstack[c]{.6050\\{\scriptsize$\pm.083$}} & \shortstack[c]{.6896\\{\scriptsize$\pm.081$}} & \shortstack[c]{.6625\\{\scriptsize$\pm.052$}} & \shortstack[c]{.7207\\{\scriptsize$\pm.056$}} & \shortstack[c]{.6226\\{\scriptsize$\pm.038$}} & \shortstack[c]{.6048\\{\scriptsize$\pm.066$}} & \shortstack[c]{.6511\\{\scriptsize$\pm.073$}} & \shortstack[c]{.5887\\{\scriptsize$\pm.098$}} & \shortstack[c]{.6431\\{\scriptsize$\pm.032$}} \\
2 & \shortstack[c]{.6613\\{\scriptsize$\pm.056$}} & \shortstack[c]{.7471\\{\scriptsize$\pm.028$}} & \shortstack[c]{.6987\\{\scriptsize$\pm.045$}} & \shortstack[c]{.7612\\{\scriptsize$\pm.043$}} & \shortstack[c]{.6465\\{\scriptsize$\pm.023$}} & \shortstack[c]{.6082\\{\scriptsize$\pm.066$}} & \shortstack[c]{.6606\\{\scriptsize$\pm.059$}} & \shortstack[c]{.6232\\{\scriptsize$\pm.083$}} & \shortstack[c]{.6759\\{\scriptsize$\pm.015$}} \\
3 & \shortstack[c]{.6775\\{\scriptsize$\pm.038$}} & \shortstack[c]{.7635\\{\scriptsize$\pm.026$}} & \shortstack[c]{.7244\\{\scriptsize$\pm.024$}} & \shortstack[c]{.7895\\{\scriptsize$\pm.037$}} & \shortstack[c]{.6544\\{\scriptsize$\pm.021$}} & \shortstack[c]{.6166\\{\scriptsize$\pm.053$}} & \shortstack[c]{.6706\\{\scriptsize$\pm.067$}} & \shortstack[c]{.6240\\{\scriptsize$\pm.079$}} & \shortstack[c]{.6900\\{\scriptsize$\pm.015$}} \\
4 & \shortstack[c]{.6881\\{\scriptsize$\pm.018$}} & \shortstack[c]{.7751\\{\scriptsize$\pm.022$}} & \shortstack[c]{.7266\\{\scriptsize$\pm.018$}} & \shortstack[c]{.8000\\{\scriptsize$\pm.026$}} & \shortstack[c]{.6625\\{\scriptsize$\pm.017$}} & \shortstack[c]{.6080\\{\scriptsize$\pm.048$}} & \shortstack[c]{.6772\\{\scriptsize$\pm.062$}} & \shortstack[c]{.6315\\{\scriptsize$\pm.093$}} & \shortstack[c]{.6961\\{\scriptsize$\pm.015$}} \\
5 & \shortstack[c]{.6910\\{\scriptsize$\pm.016$}} & \shortstack[c]{.7804\\{\scriptsize$\pm.018$}} & \shortstack[c]{.7312\\{\scriptsize$\pm.017$}} & \shortstack[c]{.8072\\{\scriptsize$\pm.022$}} & \shortstack[c]{.6650\\{\scriptsize$\pm.015$}} & \shortstack[c]{.6210\\{\scriptsize$\pm.043$}} & \shortstack[c]{.6935\\{\scriptsize$\pm.068$}} & \shortstack[c]{.6439\\{\scriptsize$\pm.094$}} & \shortstack[c]{.7042\\{\scriptsize$\pm.013$}} \\
6 & \shortstack[c]{.6967\\{\scriptsize$\pm.010$}} & \shortstack[c]{.7846\\{\scriptsize$\pm.016$}} & \shortstack[c]{.7315\\{\scriptsize$\pm.016$}} & \shortstack[c]{.8075\\{\scriptsize$\pm.026$}} & \shortstack[c]{.6685\\{\scriptsize$\pm.013$}} & \shortstack[c]{.6304\\{\scriptsize$\pm.036$}} & \shortstack[c]{.6967\\{\scriptsize$\pm.058$}} & \shortstack[c]{.6672\\{\scriptsize$\pm.082$}} & \shortstack[c]{.7104\\{\scriptsize$\pm.011$}} \\
7 & \shortstack[c]{.6983\\{\scriptsize$\pm.010$}} & \shortstack[c]{.7881\\{\scriptsize$\pm.015$}} & \shortstack[c]{.7353\\{\scriptsize$\pm.015$}} & \shortstack[c]{.8106\\{\scriptsize$\pm.024$}} & \shortstack[c]{.6724\\{\scriptsize$\pm.013$}} & \shortstack[c]{.6381\\{\scriptsize$\pm.032$}} & \shortstack[c]{.7030\\{\scriptsize$\pm.047$}} & \shortstack[c]{.6832\\{\scriptsize$\pm.079$}} & \shortstack[c]{.7161\\{\scriptsize$\pm.012$}} \\
8 & \shortstack[c]{.7014\\{\scriptsize$\pm.007$}} & \shortstack[c]{.7916\\{\scriptsize$\pm.015$}} & \shortstack[c]{.7404\\{\scriptsize$\pm.014$}} & \shortstack[c]{.8147\\{\scriptsize$\pm.021$}} & \shortstack[c]{.6769\\{\scriptsize$\pm.009$}} & \shortstack[c]{.6426\\{\scriptsize$\pm.027$}} & \shortstack[c]{.7068\\{\scriptsize$\pm.040$}} & \shortstack[c]{.6962\\{\scriptsize$\pm.066$}} & \shortstack[c]{.7213\\{\scriptsize$\pm.010$}} \\
9 & \shortstack[c]{.7030\\{\scriptsize$\pm.008$}} & \shortstack[c]{.7928\\{\scriptsize$\pm.015$}} & \shortstack[c]{.7412\\{\scriptsize$\pm.013$}} & \shortstack[c]{.8135\\{\scriptsize$\pm.019$}} & \shortstack[c]{.6780\\{\scriptsize$\pm.007$}} & \shortstack[c]{.6487\\{\scriptsize$\pm.026$}} & \shortstack[c]{.7172\\{\scriptsize$\pm.036$}} & \shortstack[c]{.7122\\{\scriptsize$\pm.044$}} & \shortstack[c]{.7258\\{\scriptsize$\pm.008$}} \\
10 & \shortstack[c]{.7046\\{\scriptsize$\pm.007$}} & \shortstack[c]{.7951\\{\scriptsize$\pm.014$}} & \shortstack[c]{.7412\\{\scriptsize$\pm.012$}} & \shortstack[c]{.8134\\{\scriptsize$\pm.017$}} & \shortstack[c]{.6793\\{\scriptsize$\pm.006$}} & \shortstack[c]{.6491\\{\scriptsize$\pm.026$}} & \shortstack[c]{.7197\\{\scriptsize$\pm.036$}} & \shortstack[c]{.7325\\{\scriptsize$\pm.032$}} & \shortstack[c]{.7293\\{\scriptsize$\pm.007$}} \\
11 & \shortstack[c]{.7056\\{\scriptsize$\pm.006$}} & \shortstack[c]{.7976\\{\scriptsize$\pm.012$}} & \shortstack[c]{.7452\\{\scriptsize$\pm.008$}} & \shortstack[c]{.8182\\{\scriptsize$\pm.012$}} & \shortstack[c]{.6803\\{\scriptsize$\pm.005$}} & \shortstack[c]{.6509\\{\scriptsize$\pm.024$}} & \shortstack[c]{.7215\\{\scriptsize$\pm.029$}} & \shortstack[c]{.7395\\{\scriptsize$\pm.033$}} & \shortstack[c]{.7324\\{\scriptsize$\pm.006$}} \\
12 & \shortstack[c]{.7080\\{\scriptsize$\pm.005$}} & \shortstack[c]{.7991\\{\scriptsize$\pm.010$}} & \shortstack[c]{.7458\\{\scriptsize$\pm.006$}} & \shortstack[c]{.8187\\{\scriptsize$\pm.008$}} & \shortstack[c]{.6803\\{\scriptsize$\pm.004$}} & \shortstack[c]{.6533\\{\scriptsize$\pm.021$}} & \shortstack[c]{.7204\\{\scriptsize$\pm.020$}} & \shortstack[c]{.7436\\{\scriptsize$\pm.032$}} & \shortstack[c]{.7337\\{\scriptsize$\pm.004$}} \\
13 & \shortstack[c]{.7106\\{\scriptsize$\pm.004$}} & \shortstack[c]{.7997\\{\scriptsize$\pm.009$}} & \shortstack[c]{.7460\\{\scriptsize$\pm.005$}} & \shortstack[c]{.8190\\{\scriptsize$\pm.007$}} & \shortstack[c]{.6810\\{\scriptsize$\pm.002$}} & \shortstack[c]{.6590\\{\scriptsize$\pm.021$}} & \shortstack[c]{.7237\\{\scriptsize$\pm.016$}} & \shortstack[c]{.7506\\{\scriptsize$\pm.026$}} & \shortstack[c]{.7362\\{\scriptsize$\pm.004$}} \\
14 & \shortstack[c]{.7118\\{\scriptsize$\pm.004$}} & \shortstack[c]{.8037\\{\scriptsize$\pm.006$}} & \shortstack[c]{.7460\\{\scriptsize$\pm.004$}} & \shortstack[c]{.8196\\{\scriptsize$\pm.005$}} & \shortstack[c]{.6811\\{\scriptsize$\pm.002$}} & \shortstack[c]{.6668\\{\scriptsize$\pm.016$}} & \shortstack[c]{.7199\\{\scriptsize$\pm.011$}} & \shortstack[c]{.7634\\{\scriptsize$\pm.018$}} & \shortstack[c]{.7390\\{\scriptsize$\pm.004$}} \\
15 & \shortstack[c]{.7137\\{\scriptsize$\pm.000$}} & \shortstack[c]{.8053\\{\scriptsize$\pm.000$}} & \shortstack[c]{.7469\\{\scriptsize$\pm.000$}} & \shortstack[c]{.8216\\{\scriptsize$\pm.000$}} & \shortstack[c]{.6811\\{\scriptsize$\pm.000$}} & \shortstack[c]{.6718\\{\scriptsize$\pm.000$}} & \shortstack[c]{.7200\\{\scriptsize$\pm.000$}} & \shortstack[c]{.7692\\{\scriptsize$\pm.000$}} & \shortstack[c]{.7412\\{\scriptsize$\pm.000$}} \\
\bottomrule
\end{tabular}}
\end{table}

\clearpage
\begin{table}[h]
\centering
\small
\setlength{\tabcolsep}{2.2pt}
\renewcommand{\arraystretch}{1.35}
\caption{SCAR-Agreement: per-pipeline feature-addition values underlying \Cref{fig:accretion}. Each cell shows mean AUC above its $\pm1$ SD across 30 random feature orders. This SD measures feature-order variation, not bootstrap uncertainty. The final column gives the plotted mean across eight pipelines and its across-order SD. The constant Min-kNN reference is given in \Cref{tab:aggregation-per-pipeline}.}
\label{tab:feature-addition-agreement}
\fitwidth{%
\begin{tabular}{lccccccccc}
\toprule
Features & \sJustRL{} & \sDAPO{} & \sSimpleRL{} & \sORZ{} & \shortstack{OLMo\\GSM8K} & \shortstack{Qwen\\AIME25} & \shortstack{Qwen\\AIME26} & \shortstack{DS-Math\\AIME25} & Mean \\
\midrule
1 & \shortstack[c]{.6050\\{\scriptsize$\pm.083$}} & \shortstack[c]{.6896\\{\scriptsize$\pm.081$}} & \shortstack[c]{.6625\\{\scriptsize$\pm.052$}} & \shortstack[c]{.7207\\{\scriptsize$\pm.056$}} & \shortstack[c]{.6226\\{\scriptsize$\pm.038$}} & \shortstack[c]{.6048\\{\scriptsize$\pm.066$}} & \shortstack[c]{.6511\\{\scriptsize$\pm.073$}} & \shortstack[c]{.5887\\{\scriptsize$\pm.098$}} & \shortstack[c]{.6431\\{\scriptsize$\pm.032$}} \\
2 & \shortstack[c]{.6593\\{\scriptsize$\pm.055$}} & \shortstack[c]{.7491\\{\scriptsize$\pm.027$}} & \shortstack[c]{.7017\\{\scriptsize$\pm.041$}} & \shortstack[c]{.7636\\{\scriptsize$\pm.039$}} & \shortstack[c]{.6469\\{\scriptsize$\pm.022$}} & \shortstack[c]{.6123\\{\scriptsize$\pm.062$}} & \shortstack[c]{.6690\\{\scriptsize$\pm.057$}} & \shortstack[c]{.6272\\{\scriptsize$\pm.080$}} & \shortstack[c]{.6786\\{\scriptsize$\pm.015$}} \\
3 & \shortstack[c]{.6746\\{\scriptsize$\pm.038$}} & \shortstack[c]{.7651\\{\scriptsize$\pm.023$}} & \shortstack[c]{.7263\\{\scriptsize$\pm.024$}} & \shortstack[c]{.7905\\{\scriptsize$\pm.032$}} & \shortstack[c]{.6546\\{\scriptsize$\pm.021$}} & \shortstack[c]{.6157\\{\scriptsize$\pm.052$}} & \shortstack[c]{.6858\\{\scriptsize$\pm.058$}} & \shortstack[c]{.6512\\{\scriptsize$\pm.079$}} & \shortstack[c]{.6955\\{\scriptsize$\pm.016$}} \\
4 & \shortstack[c]{.6871\\{\scriptsize$\pm.017$}} & \shortstack[c]{.7742\\{\scriptsize$\pm.018$}} & \shortstack[c]{.7282\\{\scriptsize$\pm.020$}} & \shortstack[c]{.7995\\{\scriptsize$\pm.022$}} & \shortstack[c]{.6629\\{\scriptsize$\pm.017$}} & \shortstack[c]{.6072\\{\scriptsize$\pm.044$}} & \shortstack[c]{.6920\\{\scriptsize$\pm.054$}} & \shortstack[c]{.6581\\{\scriptsize$\pm.097$}} & \shortstack[c]{.7011\\{\scriptsize$\pm.016$}} \\
5 & \shortstack[c]{.6897\\{\scriptsize$\pm.014$}} & \shortstack[c]{.7792\\{\scriptsize$\pm.015$}} & \shortstack[c]{.7317\\{\scriptsize$\pm.017$}} & \shortstack[c]{.8051\\{\scriptsize$\pm.020$}} & \shortstack[c]{.6656\\{\scriptsize$\pm.016$}} & \shortstack[c]{.6185\\{\scriptsize$\pm.036$}} & \shortstack[c]{.6963\\{\scriptsize$\pm.056$}} & \shortstack[c]{.6586\\{\scriptsize$\pm.097$}} & \shortstack[c]{.7056\\{\scriptsize$\pm.013$}} \\
6 & \shortstack[c]{.6849\\{\scriptsize$\pm.047$}} & \shortstack[c]{.7811\\{\scriptsize$\pm.011$}} & \shortstack[c]{.7318\\{\scriptsize$\pm.016$}} & \shortstack[c]{.8024\\{\scriptsize$\pm.022$}} & \shortstack[c]{.6687\\{\scriptsize$\pm.013$}} & \shortstack[c]{.6297\\{\scriptsize$\pm.036$}} & \shortstack[c]{.7071\\{\scriptsize$\pm.046$}} & \shortstack[c]{.6672\\{\scriptsize$\pm.082$}} & \shortstack[c]{.7091\\{\scriptsize$\pm.011$}} \\
7 & \shortstack[c]{.6871\\{\scriptsize$\pm.047$}} & \shortstack[c]{.7840\\{\scriptsize$\pm.011$}} & \shortstack[c]{.7364\\{\scriptsize$\pm.016$}} & \shortstack[c]{.8052\\{\scriptsize$\pm.022$}} & \shortstack[c]{.6722\\{\scriptsize$\pm.013$}} & \shortstack[c]{.6371\\{\scriptsize$\pm.031$}} & \shortstack[c]{.7132\\{\scriptsize$\pm.038$}} & \shortstack[c]{.6798\\{\scriptsize$\pm.080$}} & \shortstack[c]{.7144\\{\scriptsize$\pm.011$}} \\
8 & \shortstack[c]{.7006\\{\scriptsize$\pm.010$}} & \shortstack[c]{.7854\\{\scriptsize$\pm.009$}} & \shortstack[c]{.7397\\{\scriptsize$\pm.014$}} & \shortstack[c]{.8079\\{\scriptsize$\pm.019$}} & \shortstack[c]{.6766\\{\scriptsize$\pm.009$}} & \shortstack[c]{.6410\\{\scriptsize$\pm.029$}} & \shortstack[c]{.7215\\{\scriptsize$\pm.027$}} & \shortstack[c]{.6825\\{\scriptsize$\pm.067$}} & \shortstack[c]{.7194\\{\scriptsize$\pm.009$}} \\
9 & \shortstack[c]{.7022\\{\scriptsize$\pm.009$}} & \shortstack[c]{.7865\\{\scriptsize$\pm.008$}} & \shortstack[c]{.7406\\{\scriptsize$\pm.013$}} & \shortstack[c]{.8065\\{\scriptsize$\pm.017$}} & \shortstack[c]{.6776\\{\scriptsize$\pm.008$}} & \shortstack[c]{.6462\\{\scriptsize$\pm.023$}} & \shortstack[c]{.7261\\{\scriptsize$\pm.027$}} & \shortstack[c]{.6926\\{\scriptsize$\pm.049$}} & \shortstack[c]{.7223\\{\scriptsize$\pm.008$}} \\
10 & \shortstack[c]{.7036\\{\scriptsize$\pm.008$}} & \shortstack[c]{.7869\\{\scriptsize$\pm.007$}} & \shortstack[c]{.7402\\{\scriptsize$\pm.011$}} & \shortstack[c]{.8052\\{\scriptsize$\pm.014$}} & \shortstack[c]{.6788\\{\scriptsize$\pm.006$}} & \shortstack[c]{.6494\\{\scriptsize$\pm.021$}} & \shortstack[c]{.7233\\{\scriptsize$\pm.025$}} & \shortstack[c]{.7082\\{\scriptsize$\pm.036$}} & \shortstack[c]{.7244\\{\scriptsize$\pm.007$}} \\
11 & \shortstack[c]{.7048\\{\scriptsize$\pm.007$}} & \shortstack[c]{.7885\\{\scriptsize$\pm.006$}} & \shortstack[c]{.7438\\{\scriptsize$\pm.006$}} & \shortstack[c]{.8091\\{\scriptsize$\pm.010$}} & \shortstack[c]{.6800\\{\scriptsize$\pm.005$}} & \shortstack[c]{.6532\\{\scriptsize$\pm.021$}} & \shortstack[c]{.7250\\{\scriptsize$\pm.023$}} & \shortstack[c]{.7152\\{\scriptsize$\pm.036$}} & \shortstack[c]{.7275\\{\scriptsize$\pm.007$}} \\
12 & \shortstack[c]{.7078\\{\scriptsize$\pm.007$}} & \shortstack[c]{.7896\\{\scriptsize$\pm.005$}} & \shortstack[c]{.7442\\{\scriptsize$\pm.005$}} & \shortstack[c]{.8097\\{\scriptsize$\pm.007$}} & \shortstack[c]{.6799\\{\scriptsize$\pm.004$}} & \shortstack[c]{.6530\\{\scriptsize$\pm.015$}} & \shortstack[c]{.7273\\{\scriptsize$\pm.014$}} & \shortstack[c]{.7232\\{\scriptsize$\pm.030$}} & \shortstack[c]{.7294\\{\scriptsize$\pm.005$}} \\
13 & \shortstack[c]{.7110\\{\scriptsize$\pm.006$}} & \shortstack[c]{.7896\\{\scriptsize$\pm.004$}} & \shortstack[c]{.7449\\{\scriptsize$\pm.004$}} & \shortstack[c]{.8102\\{\scriptsize$\pm.005$}} & \shortstack[c]{.6805\\{\scriptsize$\pm.002$}} & \shortstack[c]{.6540\\{\scriptsize$\pm.016$}} & \shortstack[c]{.7268\\{\scriptsize$\pm.011$}} & \shortstack[c]{.7241\\{\scriptsize$\pm.028$}} & \shortstack[c]{.7302\\{\scriptsize$\pm.004$}} \\
14 & \shortstack[c]{.7128\\{\scriptsize$\pm.005$}} & \shortstack[c]{.7908\\{\scriptsize$\pm.003$}} & \shortstack[c]{.7453\\{\scriptsize$\pm.003$}} & \shortstack[c]{.8103\\{\scriptsize$\pm.004$}} & \shortstack[c]{.6803\\{\scriptsize$\pm.002$}} & \shortstack[c]{.6533\\{\scriptsize$\pm.013$}} & \shortstack[c]{.7295\\{\scriptsize$\pm.013$}} & \shortstack[c]{.7270\\{\scriptsize$\pm.021$}} & \shortstack[c]{.7312\\{\scriptsize$\pm.003$}} \\
15 & \shortstack[c]{.7155\\{\scriptsize$\pm.000$}} & \shortstack[c]{.7910\\{\scriptsize$\pm.000$}} & \shortstack[c]{.7464\\{\scriptsize$\pm.000$}} & \shortstack[c]{.8119\\{\scriptsize$\pm.000$}} & \shortstack[c]{.6804\\{\scriptsize$\pm.000$}} & \shortstack[c]{.6513\\{\scriptsize$\pm.000$}} & \shortstack[c]{.7378\\{\scriptsize$\pm.000$}} & \shortstack[c]{.7179\\{\scriptsize$\pm.000$}} & \shortstack[c]{.7315\\{\scriptsize$\pm.000$}} \\
\bottomrule
\end{tabular}}
\end{table}

\clearpage
\begin{table}[h]
\centering
\small
\setlength{\tabcolsep}{2.2pt}
\renewcommand{\arraystretch}{1.35}
\caption{SCAR-Uniform: per-pipeline feature-addition values underlying \Cref{fig:accretion}. Each cell shows mean AUC above its $\pm1$ SD across 30 random feature orders. This SD measures feature-order variation, not bootstrap uncertainty. The final column gives the plotted mean across eight pipelines and its across-order SD. The constant Min-kNN reference is given in \Cref{tab:aggregation-per-pipeline}.}
\label{tab:feature-addition-uniform}
\fitwidth{%
\begin{tabular}{lccccccccc}
\toprule
Features & \sJustRL{} & \sDAPO{} & \sSimpleRL{} & \sORZ{} & \shortstack{OLMo\\GSM8K} & \shortstack{Qwen\\AIME25} & \shortstack{Qwen\\AIME26} & \shortstack{DS-Math\\AIME25} & Mean \\
\midrule
1 & \shortstack[c]{.6050\\{\scriptsize$\pm.083$}} & \shortstack[c]{.6896\\{\scriptsize$\pm.081$}} & \shortstack[c]{.6625\\{\scriptsize$\pm.052$}} & \shortstack[c]{.7207\\{\scriptsize$\pm.056$}} & \shortstack[c]{.6226\\{\scriptsize$\pm.038$}} & \shortstack[c]{.6048\\{\scriptsize$\pm.066$}} & \shortstack[c]{.6511\\{\scriptsize$\pm.073$}} & \shortstack[c]{.5887\\{\scriptsize$\pm.098$}} & \shortstack[c]{.6431\\{\scriptsize$\pm.032$}} \\
2 & \shortstack[c]{.6593\\{\scriptsize$\pm.055$}} & \shortstack[c]{.7491\\{\scriptsize$\pm.027$}} & \shortstack[c]{.7017\\{\scriptsize$\pm.041$}} & \shortstack[c]{.7636\\{\scriptsize$\pm.039$}} & \shortstack[c]{.6469\\{\scriptsize$\pm.022$}} & \shortstack[c]{.6123\\{\scriptsize$\pm.062$}} & \shortstack[c]{.6690\\{\scriptsize$\pm.057$}} & \shortstack[c]{.6272\\{\scriptsize$\pm.080$}} & \shortstack[c]{.6786\\{\scriptsize$\pm.015$}} \\
3 & \shortstack[c]{.6744\\{\scriptsize$\pm.038$}} & \shortstack[c]{.7651\\{\scriptsize$\pm.023$}} & \shortstack[c]{.7270\\{\scriptsize$\pm.024$}} & \shortstack[c]{.7905\\{\scriptsize$\pm.032$}} & \shortstack[c]{.6546\\{\scriptsize$\pm.021$}} & \shortstack[c]{.6150\\{\scriptsize$\pm.051$}} & \shortstack[c]{.6863\\{\scriptsize$\pm.057$}} & \shortstack[c]{.6498\\{\scriptsize$\pm.078$}} & \shortstack[c]{.6953\\{\scriptsize$\pm.016$}} \\
4 & \shortstack[c]{.6856\\{\scriptsize$\pm.017$}} & \shortstack[c]{.7755\\{\scriptsize$\pm.018$}} & \shortstack[c]{.7338\\{\scriptsize$\pm.016$}} & \shortstack[c]{.7994\\{\scriptsize$\pm.022$}} & \shortstack[c]{.6629\\{\scriptsize$\pm.016$}} & \shortstack[c]{.6068\\{\scriptsize$\pm.047$}} & \shortstack[c]{.6984\\{\scriptsize$\pm.052$}} & \shortstack[c]{.6583\\{\scriptsize$\pm.082$}} & \shortstack[c]{.7026\\{\scriptsize$\pm.015$}} \\
5 & \shortstack[c]{.6889\\{\scriptsize$\pm.015$}} & \shortstack[c]{.7800\\{\scriptsize$\pm.015$}} & \shortstack[c]{.7379\\{\scriptsize$\pm.013$}} & \shortstack[c]{.8047\\{\scriptsize$\pm.019$}} & \shortstack[c]{.6657\\{\scriptsize$\pm.015$}} & \shortstack[c]{.6152\\{\scriptsize$\pm.041$}} & \shortstack[c]{.7061\\{\scriptsize$\pm.052$}} & \shortstack[c]{.6798\\{\scriptsize$\pm.074$}} & \shortstack[c]{.7098\\{\scriptsize$\pm.013$}} \\
6 & \shortstack[c]{.6954\\{\scriptsize$\pm.011$}} & \shortstack[c]{.7827\\{\scriptsize$\pm.010$}} & \shortstack[c]{.7366\\{\scriptsize$\pm.012$}} & \shortstack[c]{.8043\\{\scriptsize$\pm.020$}} & \shortstack[c]{.6693\\{\scriptsize$\pm.013$}} & \shortstack[c]{.6238\\{\scriptsize$\pm.034$}} & \shortstack[c]{.7150\\{\scriptsize$\pm.047$}} & \shortstack[c]{.6935\\{\scriptsize$\pm.083$}} & \shortstack[c]{.7151\\{\scriptsize$\pm.012$}} \\
7 & \shortstack[c]{.6981\\{\scriptsize$\pm.011$}} & \shortstack[c]{.7853\\{\scriptsize$\pm.010$}} & \shortstack[c]{.7409\\{\scriptsize$\pm.013$}} & \shortstack[c]{.8065\\{\scriptsize$\pm.020$}} & \shortstack[c]{.6728\\{\scriptsize$\pm.013$}} & \shortstack[c]{.6328\\{\scriptsize$\pm.030$}} & \shortstack[c]{.7234\\{\scriptsize$\pm.041$}} & \shortstack[c]{.7077\\{\scriptsize$\pm.071$}} & \shortstack[c]{.7209\\{\scriptsize$\pm.012$}} \\
8 & \shortstack[c]{.7010\\{\scriptsize$\pm.009$}} & \shortstack[c]{.7874\\{\scriptsize$\pm.008$}} & \shortstack[c]{.7433\\{\scriptsize$\pm.013$}} & \shortstack[c]{.8093\\{\scriptsize$\pm.019$}} & \shortstack[c]{.6771\\{\scriptsize$\pm.009$}} & \shortstack[c]{.6378\\{\scriptsize$\pm.026$}} & \shortstack[c]{.7339\\{\scriptsize$\pm.030$}} & \shortstack[c]{.7168\\{\scriptsize$\pm.056$}} & \shortstack[c]{.7258\\{\scriptsize$\pm.010$}} \\
9 & \shortstack[c]{.7028\\{\scriptsize$\pm.008$}} & \shortstack[c]{.7886\\{\scriptsize$\pm.008$}} & \shortstack[c]{.7436\\{\scriptsize$\pm.011$}} & \shortstack[c]{.8084\\{\scriptsize$\pm.016$}} & \shortstack[c]{.6780\\{\scriptsize$\pm.007$}} & \shortstack[c]{.6426\\{\scriptsize$\pm.021$}} & \shortstack[c]{.7341\\{\scriptsize$\pm.027$}} & \shortstack[c]{.7159\\{\scriptsize$\pm.060$}} & \shortstack[c]{.7267\\{\scriptsize$\pm.011$}} \\
10 & \shortstack[c]{.7036\\{\scriptsize$\pm.007$}} & \shortstack[c]{.7886\\{\scriptsize$\pm.007$}} & \shortstack[c]{.7420\\{\scriptsize$\pm.010$}} & \shortstack[c]{.8072\\{\scriptsize$\pm.014$}} & \shortstack[c]{.6793\\{\scriptsize$\pm.006$}} & \shortstack[c]{.6462\\{\scriptsize$\pm.019$}} & \shortstack[c]{.7390\\{\scriptsize$\pm.026$}} & \shortstack[c]{.7202\\{\scriptsize$\pm.053$}} & \shortstack[c]{.7283\\{\scriptsize$\pm.009$}} \\
11 & \shortstack[c]{.7046\\{\scriptsize$\pm.007$}} & \shortstack[c]{.7901\\{\scriptsize$\pm.005$}} & \shortstack[c]{.7451\\{\scriptsize$\pm.006$}} & \shortstack[c]{.8107\\{\scriptsize$\pm.010$}} & \shortstack[c]{.6804\\{\scriptsize$\pm.005$}} & \shortstack[c]{.6463\\{\scriptsize$\pm.016$}} & \shortstack[c]{.7416\\{\scriptsize$\pm.020$}} & \shortstack[c]{.7256\\{\scriptsize$\pm.041$}} & \shortstack[c]{.7306\\{\scriptsize$\pm.007$}} \\
12 & \shortstack[c]{.7071\\{\scriptsize$\pm.006$}} & \shortstack[c]{.7913\\{\scriptsize$\pm.004$}} & \shortstack[c]{.7452\\{\scriptsize$\pm.005$}} & \shortstack[c]{.8119\\{\scriptsize$\pm.007$}} & \shortstack[c]{.6803\\{\scriptsize$\pm.004$}} & \shortstack[c]{.6491\\{\scriptsize$\pm.015$}} & \shortstack[c]{.7439\\{\scriptsize$\pm.016$}} & \shortstack[c]{.7258\\{\scriptsize$\pm.033$}} & \shortstack[c]{.7318\\{\scriptsize$\pm.005$}} \\
13 & \shortstack[c]{.7093\\{\scriptsize$\pm.005$}} & \shortstack[c]{.7919\\{\scriptsize$\pm.004$}} & \shortstack[c]{.7462\\{\scriptsize$\pm.004$}} & \shortstack[c]{.8129\\{\scriptsize$\pm.006$}} & \shortstack[c]{.6807\\{\scriptsize$\pm.002$}} & \shortstack[c]{.6530\\{\scriptsize$\pm.012$}} & \shortstack[c]{.7486\\{\scriptsize$\pm.007$}} & \shortstack[c]{.7294\\{\scriptsize$\pm.025$}} & \shortstack[c]{.7340\\{\scriptsize$\pm.005$}} \\
14 & \shortstack[c]{.7110\\{\scriptsize$\pm.004$}} & \shortstack[c]{.7931\\{\scriptsize$\pm.002$}} & \shortstack[c]{.7466\\{\scriptsize$\pm.003$}} & \shortstack[c]{.8133\\{\scriptsize$\pm.004$}} & \shortstack[c]{.6807\\{\scriptsize$\pm.002$}} & \shortstack[c]{.6538\\{\scriptsize$\pm.010$}} & \shortstack[c]{.7511\\{\scriptsize$\pm.006$}} & \shortstack[c]{.7325\\{\scriptsize$\pm.014$}} & \shortstack[c]{.7353\\{\scriptsize$\pm.003$}} \\
15 & \shortstack[c]{.7128\\{\scriptsize$\pm.000$}} & \shortstack[c]{.7934\\{\scriptsize$\pm.000$}} & \shortstack[c]{.7480\\{\scriptsize$\pm.000$}} & \shortstack[c]{.8150\\{\scriptsize$\pm.000$}} & \shortstack[c]{.6807\\{\scriptsize$\pm.000$}} & \shortstack[c]{.6564\\{\scriptsize$\pm.000$}} & \shortstack[c]{.7511\\{\scriptsize$\pm.000$}} & \shortstack[c]{.7385\\{\scriptsize$\pm.000$}} & \shortstack[c]{.7370\\{\scriptsize$\pm.000$}} \\
\bottomrule
\end{tabular}}
\end{table}

\clearpage

% ===== F EXTRA ==============================================================
\section{Additional results and figures}
\label{app:figs}

This section provides additional visualizations supporting the main results and
ablations.

\begin{figure}[h]
\centering
\includegraphics[width=\textwidth]{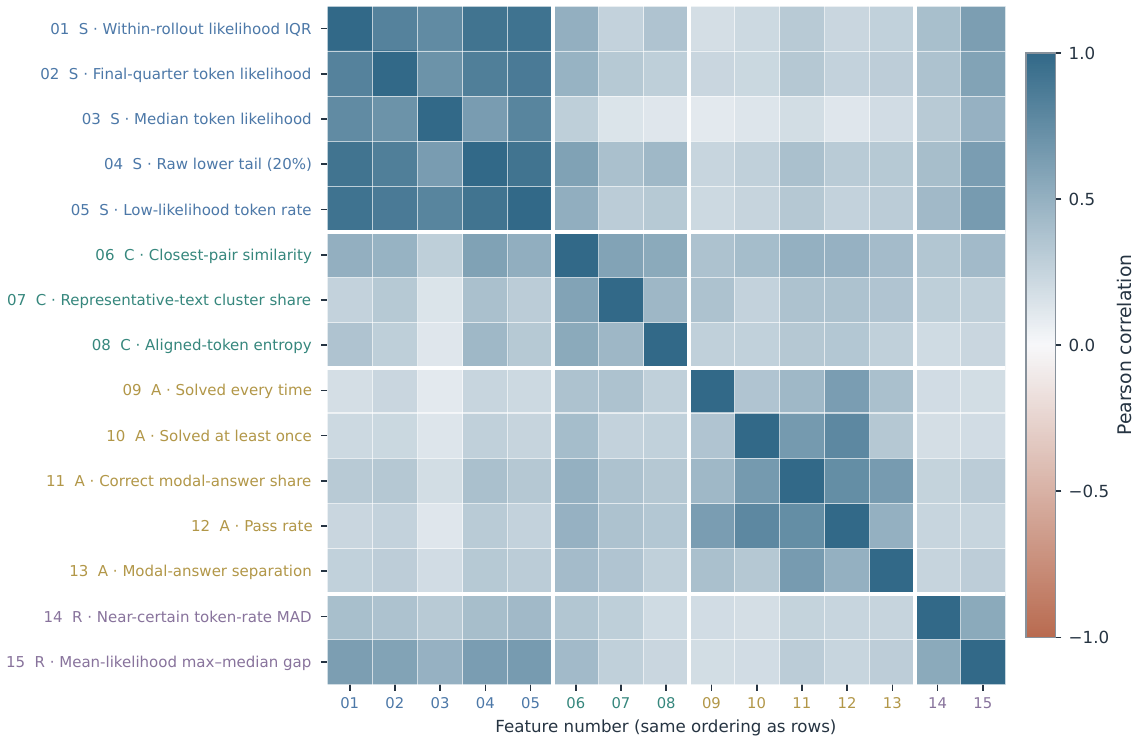}
\caption{Signature correlation across multiple experiments}
\label{fig:weights}
\end{figure}

\begin{figure}[h]
\centering
\includegraphics[width=\textwidth]{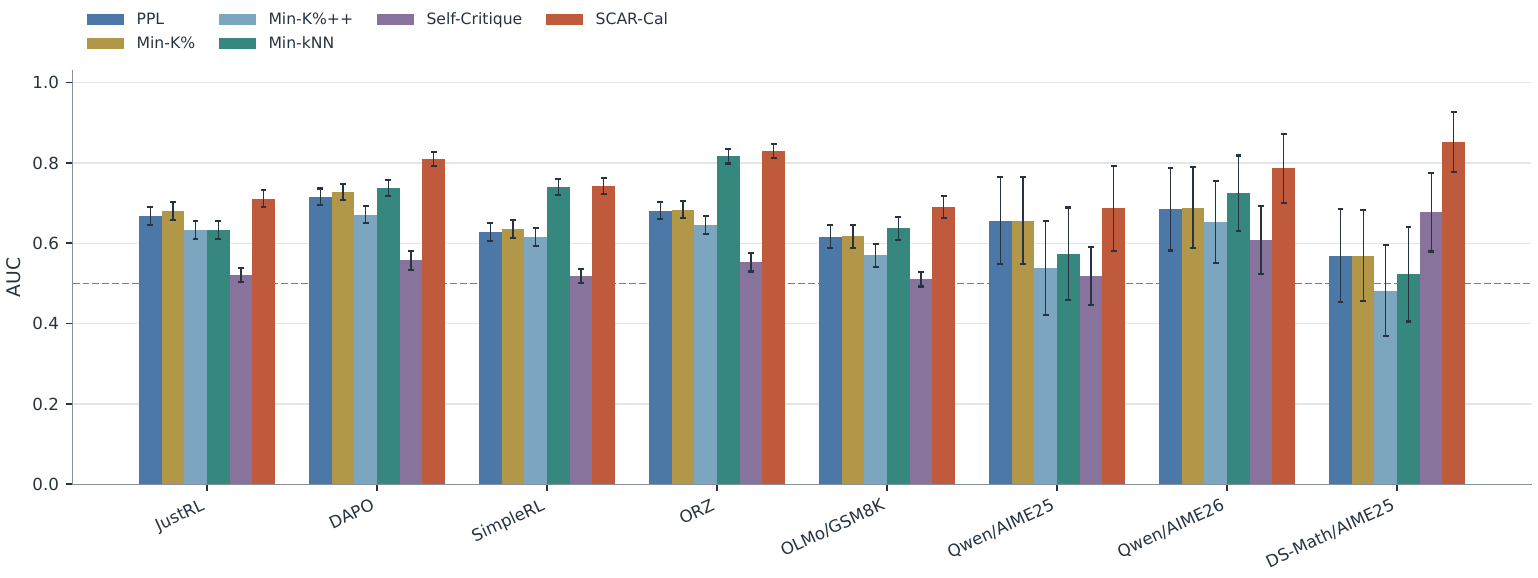}
\caption{ROC-AUC by method across the eight model--dataset pipelines. Baseline performance varies substantially across settings, whereas \scarcal{} is more consistent.}
\label{fig:perbench}
\end{figure}

\begin{figure}[h]
\centering
\begin{subfigure}[b]{0.245\textwidth}
    \centering
    \includegraphics[width=\textwidth]{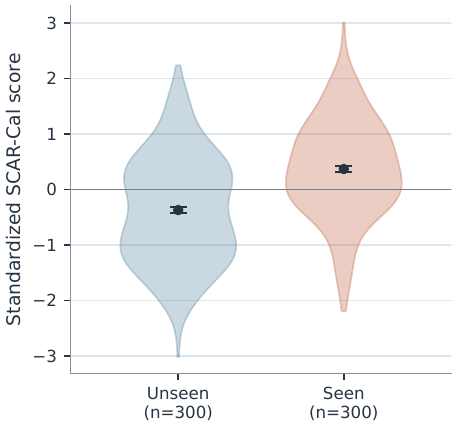}
    \caption{\sJustRL{}}
\end{subfigure}
\hfill
\begin{subfigure}[b]{0.245\textwidth}
    \centering
    \includegraphics[width=\textwidth]{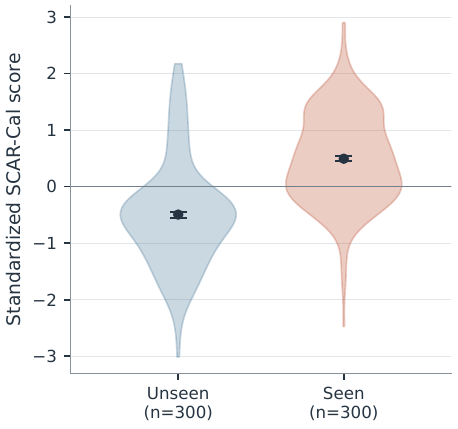}
    \caption{\sDAPO{}}
\end{subfigure}
\hfill
\begin{subfigure}[b]{0.245\textwidth}
    \centering
    \includegraphics[width=\textwidth]{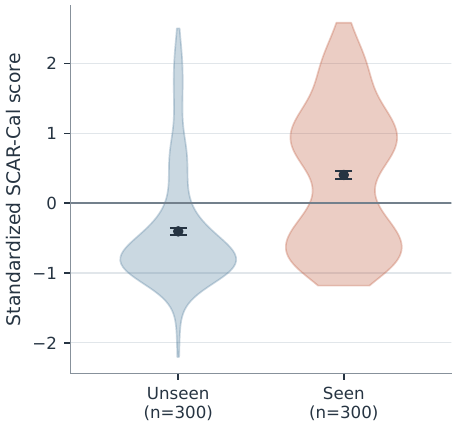}
    \caption{\sSimpleRL{}}
\end{subfigure}
\hfill
\begin{subfigure}[b]{0.245\textwidth}
    \centering
    \includegraphics[width=\textwidth]{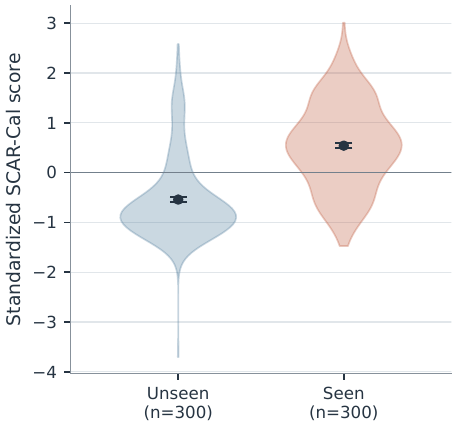}
    \caption{\sORZ{}}
\end{subfigure}

\vspace{0.6em}

\begin{subfigure}[b]{0.245\textwidth}
    \centering
    \includegraphics[width=\textwidth]{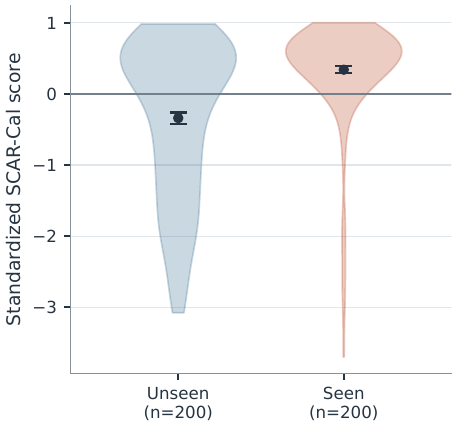}
    \caption{\sOLMo{}}
\end{subfigure}
\hfill
\begin{subfigure}[b]{0.245\textwidth}
    \centering
    \includegraphics[width=\textwidth]{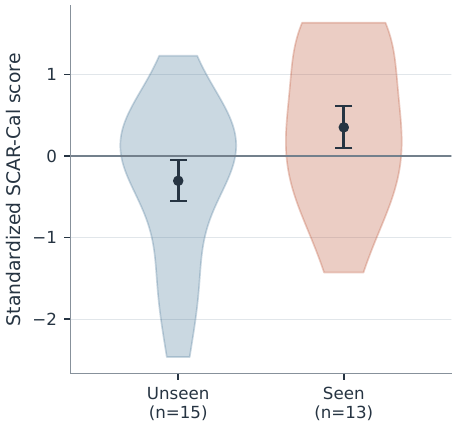}
    \caption{\sQwenFive{}}
\end{subfigure}
\hfill
\begin{subfigure}[b]{0.245\textwidth}
    \centering
    \includegraphics[width=\textwidth]{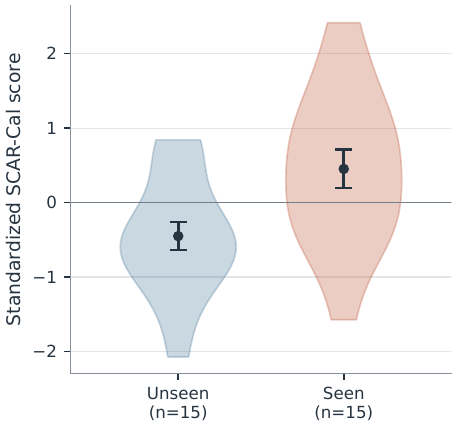}
    \caption{\sQwenSix{}}
\end{subfigure}
\hfill
\begin{subfigure}[b]{0.245\textwidth}
    \centering
    \includegraphics[width=\textwidth]{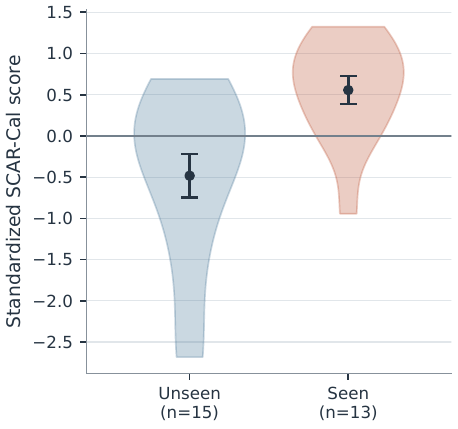}
    \caption{\sDSAime{}}
\end{subfigure}
\caption{\scarcal{} score distributions for seen and unseen prompts across all eight pipelines. Violins show the full distributions, and points indicate class means with $\pm 1$ bootstrap standard deviation.}
\label{fig:dist}
\end{figure}

\begin{figure}[h]
\centering
\includegraphics[width=\textwidth]{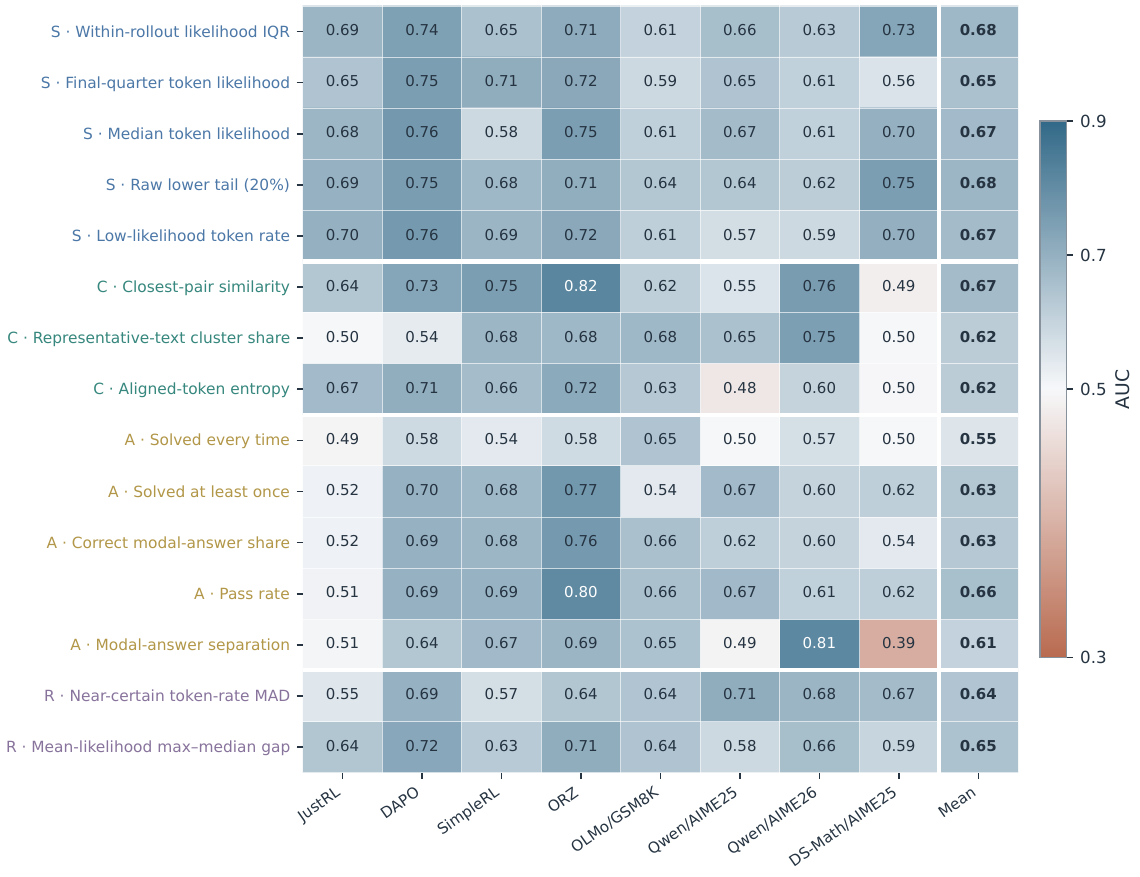}
\caption{ROC-AUC of each individual signature across the eight pipelines, with the mean shown at right. Signature informativeness varies substantially across models and datasets, motivating aggregation across complementary signatures.}
\label{fig:featheat}
\end{figure}

\clearpage
\section{Limitations}
\label{app:limitations}

SCAR is transductive: its normalization and label-free aggregation operate over a candidate pool and therefore assume that the pool contains meaningful score variation. Performance can deteriorate when the pool is extremely small or nearly single-class. SCAR also requires multiple rollouts per prompt and, in its full form, sampled-token log-probabilities and a task verifier. Finally, prompt reformulation remains an important weakness: on GSM8K, performance approaches chance under heavy paraphrasing and cover-story rewrites with resampled numbers. Our experiments focus on verifiable mathematical reasoning tasks, so it remains open whether the same four axes transfer unchanged to other RL domains.

\end{document}